\documentclass{article}
\usepackage{microtype}
\usepackage{etoolbox}
\usepackage{graphicx}
\usepackage{subcaption}
\usepackage{booktabs}
\usepackage{hyperref}

\usepackage[preprint]{icml2027}
\usepackage{amsmath}
\usepackage{amssymb}
\usepackage{mathtools}
\usepackage{amsthm}
\usepackage[capitalize,noabbrev]{cleveref}
\crefname{proposition}{Proposition}{Propositions}
\crefname{corollary}{Corollary}{Corollaries}
\theoremstyle{plain}
\newtheorem{theorem}{Theorem}
\newtheorem{proposition}[theorem]{Proposition}
\newtheorem{corollary}[theorem]{Corollary}
\newcommand{\E}{\mathbb{E}}
\newcommand{\tr}{\operatorname{tr}}
\newcommand{\Var}{\operatorname{Var}}
\newcommand{\eps}{\varepsilon}
\newcommand{\df}{\mathrm{df}_2}

\icmltitlerunning{How Much Is Left to Learn? Predicting Model Accuracy Beyond the Learning Curve}

\renewcommand{\today}{December 31, 2026}
\makeatletter
\AtBeginDocument{%
  \hypersetup{pdfsubject={Preprint}}%
  \def\icmlcorrespondingauthor@text{}%
  \patchcmd{\printAffiliationsAndNotice}{{ }Correspondence to: \icmlcorrespondingauthor@text.}{}{}{\errmessage{Unexpected preprint notice}}%
}
\makeatother

\begin{document}
\twocolumn[
  \icmltitle{How Much Is Left to Learn?\texorpdfstring{\\}{ }Predicting Model Accuracy Beyond the Learning Curve}
  \begin{icmlauthorlist}
    \icmlauthor{Zhiyan Wang}{a}
    \icmlauthor{Xinyi Xu}{a}
  \end{icmlauthorlist}
  \icmlaffiliation{a}{Independent Researcher}
  \icmlkeywords{forecasting, panel data, learning curves, sample size, minimax bounds}
  \vskip 0.3in
]
\printAffiliationsAndNotice{}

\begin{abstract}
How much would a forecasting model gain from a longer history or more observations per period? We estimate this learning surface from a small labelled pilot. For the population squared bias of ridge regression, we prove a sharp stability exponent for extrapolation. Two such curves can agree to within 0.3\% of signal energy throughout the observed range yet differ by 29\% at a sixteenfold reduction in penalty. Products of pilot outcomes provide a second source of information. For learners linear in the labels, three types of conditional second moments determine squared prediction risk. We give a rate-optimal estimator of the reduction in ridge bias squared for a known spectrum and independent Gaussian period summaries. To evaluate nonlinear learners, we use these moments to generate \emph{equal-difficulty twins} and train the learner itself at each target size. In two retrospective evaluations on 27 panels, the twins predict the rolling-test $R^2$ of ridge regression, boosted trees and a neural network with about half the error of seven curve-based baselines. They select the best learner in 75\% of cases, compared with 67\% for the strongest baseline. The advantage extends to a transformer on raw histories and to four other pilot sizes.
\end{abstract}

\section{Introduction}
One model often forecasts many series at once: the flow of rivers, the sales of shops, the returns of stocks. The first history has a few thousand rows, and more can be had by waiting, by buying older data or by adding entities. Whether that pays depends on the accuracy with ten or a hundred times as many rows. Today it is read off a curve: train on parts of the data, fit a power law or a richer family of curves, and continue it to the larger size \citep{viering2023shape,mahmood2022optimizing,yan2027beyond}.

Two things make this hard in practice. First, the rows of a panel come in periods, and all rows of a period share a shock: the market of the day, the weather of the week. More rows in a period and more periods are then different goods, and a curve in ``number of rows'' mixes them. Second, the curve is flat or noisy where it can be measured, while what matters is what it does later.

We treat a pilot as a sample from a panel. Given $T$ labelled periods with $n$ rows each, we estimate how a learner's accuracy varies with both the number of training periods $W$ and the number of rows per period $N$. The main setting also supplies unlabelled target inputs. Our results are as follows.

\begin{figure*}[t]
\centering
\includegraphics[width=\textwidth]{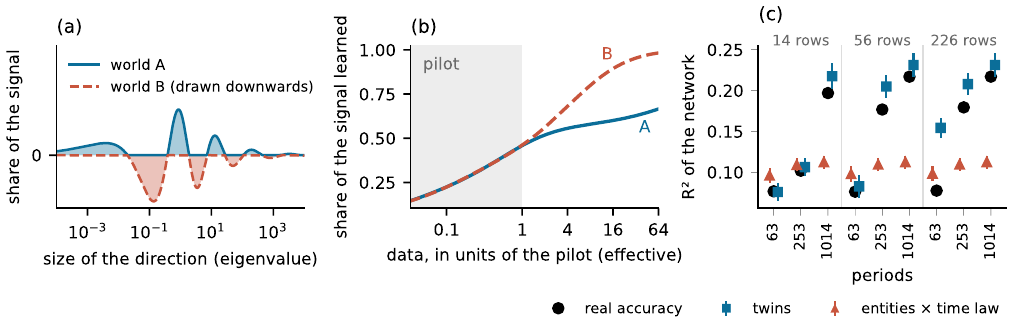}
\vskip -0.05in
\caption{One curve, two futures. (a) Two worlds whose signal lies in different directions. (b) Their population ridge bias curves agree to about 0.3\% of signal energy over the pilot range and diverge at lower penalties. The effective size in (b) is $k_0/k$. (c) The accuracy of a small network on the flow of Swiss rivers, one of the panels of the first exam, chosen because the gain there is about the median for networks. Dots show the real accuracy for three numbers of rows a period (top) and three numbers of periods (bottom). Bars show one standard deviation over eight pilots.}
\label{fig:one}
\end{figure*}

\begin{itemize}
\setlength\itemsep{0pt}
\item \textbf{Extrapolation can be unstable.} Two ridge squared-bias curves can differ by less than 0.3\% of signal energy over the observed range and by 12\% and 29\% at penalty reductions of four and sixteen (\cref{fig:one}a,b). We derive the sharp exponent for this continuation problem (\cref{sec:curve}) and test five extrapolators on data generated from the construction (\cref{sec:worlds}).
\item \textbf{What pairs reveal.} Products within and across periods separate shared variation from persistent signal. We characterize squared risk for label-linear learners, bound the cost of estimating the signal learned by ridge, and show when group energies suffice for nonlinear learners (\cref{sec:pairs}).
\item \textbf{An algorithm for any learner.} We fit a model of signal, period shocks and noise to these products, draw artificial labels and train the learner at the target size. Its performance inside the pilot provides a correction to its simulated score (\cref{sec:twins}).
\item \textbf{Two panel evaluations.} Across seven baselines the ratios of prediction errors range from .49 to .59 on fourteen panels and from .46 to .56 on thirteen more. We also evaluate model choice, the benefit of adding periods or entities, and the coverage of prediction intervals (\cref{sec:exam}).
\end{itemize}

\section{Setting}
\label{sec:setting}
Every period $t$ has its own shock, and all its rows feel it:
\begin{equation}
y = f(x) + g_t(x) + e .
\label{eq:model}
\end{equation}
Here $f$ is the same in all periods, $g_t$ is new in each and has mean zero, and $e$ is the noise of a single row. A pilot has $T$ periods with $n$ rows each. A target size is $(N, W)$: $N$ rows in each of $W$ periods. Accuracy is $R^2$ against a forecast of zero, on periods outside the training set. The accuracy at all sizes is the \emph{learning surface} of the learner.

Two periods and two rows per period suffice to observe all three kinds of pairs in \cref{sec:pairs}. With a single row per period, a common shock can be indistinguishable from row noise. With a single period, it can be indistinguishable from a persistent signal.

A learner is \emph{linear in the labels} if its forecast at $x_0$ is $\sum_a w_a y_a$ with weights that may depend on the inputs and on its own random numbers, but not on the labels. Ridge and kernel regression, Gaussian processes, nearest neighbours and networks in the kernel regime are of this kind. Boosted trees and trained networks are not.

\section{When Extrapolation Is Unstable}
\label{sec:curve}
Consider a linear signal and population ridge regression. Let $s_j>0$ be the nonzero eigenvalues of the input second moment and $b_j$ the corresponding coefficients. At penalty $k$, the squared prediction bias is
\begin{equation}
B(k) = \sum_j s_j b_j^2 \left(\frac{k}{s_j + k}\right)^2 .
\label{eq:B}
\end{equation}
Suppose we observe this curve up to a uniform error for $k\ge k_0>0$ and want its value at $k_0/M$. Here $M$ is a penalty ratio. It corresponds to growth in sample size under an inverse-size schedule, as in \cref{sec:worlds}. Signal size means $\sum_j s_jb_j^2$.

\begin{theorem}[Extrapolation is ill-posed]
\label{thm:ill}
For $M>1$, set $\gamma(M)=\frac{2}{\pi}\arcsin\frac{1}{\sqrt M}$. Consider the bias curves in \cref{eq:B}.
\textup{(a)} For every $\eps\in(0,1)$ there are two signals of the same total size, at most $1$, whose curves agree within $\eps/2$ on all of $[k_0,\infty)$ and differ at $k_0/M$ by at least $\frac{\sqrt M}{(1+\sqrt M)^2}\,\eps^{\gamma(M)}$.
\textup{(b)} If the curves of two signals of size at most $m$ agree within $\eps m$ on $[k_0,\infty)$, with $\eps\in(0,1)$, they differ at $k_0/M$ by at most $C_M\, m\,(1+\log\frac1\eps)^2\,\eps^{\gamma(M)}$.
\end{theorem}

The exponent is sharp up to logarithmic factors. It falls from $.50$ at $M=2$ to $.33$, $.16$ and $.08$ at $M=4,16,64$. Exact values on a continuous interval identify the analytic curve. With finite precision, however, both signals in (a) can agree with the same observed curve to within $\eps/4$. Any extrapolator then incurs at least half their target separation on one signal.

\textbf{Why.} The curve is the spectrum of the signal seen through the smooth filter $(k/(s+k))^2$, and extrapolating means undoing the filter. As a function of complex $k$, the difference $F$ of two curves is analytic in the plane cut along $(-\infty,0]$ and bounded away from the cut. If it is at most $\eps$ on $[k_0,\infty)$, the logarithm of $|F|$ can grow towards the cut only as fast as a harmonic function. The map $k/k_0 = \sin^2\theta$ turns the domain into a strip, on which that function is linear in $\theta$: the harmonic measure of the observed ray at $k_0/M$ is $2\arcsin(1/\sqrt M)/\pi$. Bounding the function just inside the cut costs a logarithmic factor. For part (a) we construct an $F$ that grows this fast and is still the difference of two curves with positive spectra (\cref{app:proofs}).

\Cref{fig:one}a,b illustrates the construction for $\eps=10^{-3}$, normalised by the common signal size. On eigenvalues from a US stock panel, a linear programme finds two spectra whose bias curves differ by at most 1\% of signal energy on a 120-point penalty grid and by 24\% at $k_0/4$.

\section{What Products of Outcomes Reveal}
\label{sec:pairs}
\begin{theorem}[Pairs are enough]
\label{thm:pairs}
Fix the inputs and period indices, including a test row from a separate period. For a learner linear in the labels with independent randomisation, its conditional mean squared error is linear in three sets of conditional moments: $\E[y_a y_b\mid X]$ for rows from different periods, for distinct rows of one period, and $\E[y_a^2\mid X]$ for single rows. Matching these moments matches risk at every size and hence $1-\E[(y_0-\hat y_0)^2\mid X]/\E[y_0^2\mid X]$ for a positive denominator.
\end{theorem}

Expand the square (\cref{app:proofs}). Under \cref{eq:model}, assume conditionally centred shocks uncorrelated across periods and centred, uncorrelated row errors orthogonal to shocks. Cross-period products isolate $f(x)f(x')$. Within-period products add the shock covariance, and the diagonal also includes row noise. The empirical $R^2$ pools score components before division.

\begin{corollary}[Numbers, not shape]
\label[corollary]{cor:numbers}
Let the part of the error that depends on $f$ be $\langle f, Mf\rangle$ with $M$ in the span of operators $Q_1,\dots,Q_m$. If a random function $F$ has $\E\langle F, Q_kF\rangle = \langle f, Q_kf\rangle$ for all $k$, their expected squared errors agree, holding the remaining terms fixed. If $M$ is only within $\delta$ of the span in operator norm, these errors differ by at most $\delta(\|f\|^2 + \E\|F\|^2)$.
\end{corollary}

An artificial function has to agree with $f$ in $m$ numbers. It does not have to look like $f$. For population ridge, the same energy summaries control bias at every penalty.

\begin{proposition}[A few numbers for all sizes]
\label[proposition]{prop:few}
Divide the directions into ranges in which the largest eigenvalue is at most $\rho$ times the smallest. If two signals of size at most $1$ have the same energy $\sum s_jb_j^2$ in every range, their curves \cref{eq:B} differ by at most $\frac8{27}\log\rho$, for all $k>0$.
\end{proposition}

For $\rho>1$, at most $1+\lfloor\log(s_{\max}/s_{\min})/\log\rho\rfloor$ ranges suffice. Unlike extrapolation from noisy values of $B$, this approximation bound is uniform in the target penalty.

\textbf{The price.} For the linear model with $\E[xy]=Sb$, let $c_t$ be the mean of $xy$ over the rows of period $t$, in the coordinates of \cref{eq:B}, with mean $u = (s_jb_j)_j$ and covariance $V$, which holds the shock and the noise of a period. The reduction in population squared bias at penalty $k$ is $A(k) = \sum_j s_jb_j^2 - B(k) = u^\top D_k u$ with $D_k = \operatorname{diag}\big((s_j+2k)/(s_j+k)^2\big)$. The products of different periods give the estimate
\begin{equation}
\widehat A(k) = \frac{1}{T(T-1)}\sum_{s\neq t} c_s^\top D_k\, c_t .
\label{eq:Q}
\end{equation}

\begin{theorem}[The price at every size]
\label{thm:price}
For $T\ge2$, let $c_1,\dots,c_T$ be independent with mean $u$ and covariance $V$, and let $D = D_k$ be known.
\textup{(a)} $\widehat A(k)$ is unbiased for $A(k)$, and its variance is exactly $\frac{2\tr(DVDV)}{T(T-1)} + \frac{4u^\top DVDu}{T}$.
\textup{(b)} If $V \preceq wS$ with $S = \operatorname{diag}(s_j)$, its standard deviation is at most
\begin{equation}
\sqrt8\;\frac{w\sqrt{\df(k)}}{\sqrt{T(T-1)}} + 2\sqrt{\frac{w\,A(k)}{T}},\;
\df(k) = \sum_j\Big(\frac{s_j}{s_j+k}\Big)^2\!.
\label{eq:price}
\end{equation}
\textup{(c)} The two variance contributions in (a) give sharp rates for absolute error at fixed $k$. For Gaussian summaries with $V\succ0$, every estimator has absolute error at least $\frac12\sqrt{2\log2}\,\sqrt{\tr(DVDV)}/T$ with probability at least $1/4$ for some signal with $A(k)\le\sqrt{2\log2}\,\sqrt{\tr(DVDV)}/T$, and for each $u\ne0$ there is a local alternative such that every estimator has absolute error at least $\sqrt{u^\top DVDu/T}$ with probability at least $1/4$ for one of the two.
\end{theorem}

Here $w$ is the size of a period's shock and noise relative to the inputs, and $\df(k)$ is the number of directions in use. The first contribution decays as $1/T$ and dominates near zero. The second is proportional to $1/\sqrt T$ for a fixed, nonzero signal.

The two results explain why pilot products are useful. For normalised spectra, the worst-case precision required of the bias curve scales as $\eta^{1/\gamma(M)}$ up to logarithms for target error $\eta$. For the complementary functional $A(k_0/M)$, \cref{eq:price} instead gives a direct sampling bound. If $A\le1$, a sample of order $1+w\sqrt{\df(k_0/M)}/\eta+w/\eta^2$ independent periods suffices for root mean squared error of order $\eta$.

\subsection*{Learners that are not linear in the labels}
Even when a learner depends nonlinearly on the labels, symmetry can make the energies sufficient.

\begin{theorem}[Energies are enough for learners blind to rotations]
\label{thm:blind}
Divide the directions into groups and let $\mathcal G$ be the orthogonal maps that act inside the groups. Let outcomes be $y = h(b^\top x+c_t^\top x,\,e)$ with any function $h$. Assume positive group variances and invariance of the joint law of all inputs, shocks and errors under $(x,c_t,e)\mapsto(Ox,Oc_t,e)$ for every $O\in\mathcal G$. Let the learner be blind to $\mathcal G$: if all inputs are replaced by $Ox$, in training and at the query, the law of its forecasts stays the same. Then the law of the accuracy at every size $(N,W)$ depends on $b$ only through the energy of each group.
\end{theorem}

Two functions with the same energies are then equally hard at every size, for a network as for ridge regression. Blind are all methods that see inputs only through inner products and distances, and networks with a fully connected first layer, i.i.d. centred Gaussian initial weights and plain gradient steps, with momentum and weight decay \citep{ng2004feature,li2021why}. Trees and networks trained with Adam look at single coordinates. For them the energies fix the mean accuracy under uniform within-group rotations, and a real function that leans on a few coordinates can be easier. Simulations confirm both statements (\cref{app:blind}). On the inputs of eight real panels, turning a known function inside the ranges that our algorithm uses moves the $R^2$ by .009 for ridge regression, .024 for a network and .038 for trees on average. The noise of the measurement is .012 to .017. If only the total energy is kept, the $R^2$ moves by .026, .059 and .075.

\section{Equal-Difficulty Twins}
\label{sec:twins}
\begin{figure*}[t]
\centering
\includegraphics[width=\textwidth]{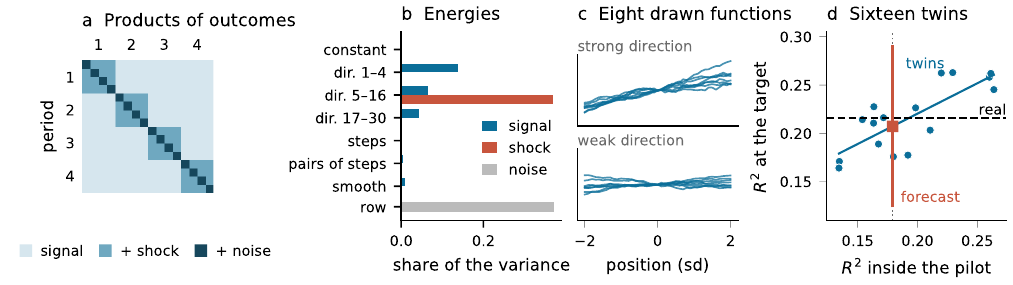}
\vskip -0.05in
\caption{The twins of one pilot: the flow of the Danube and its tributaries, boosted trees. (a) What the products of two outcomes hold, for four periods with four rows each. (b) The energies measured from them. (c) Eight drawn functions along a strong and a weak direction of the inputs. They share what the pilot has learned and differ in the rest. (d) Accuracy of the trees on sixteen twins, inside the pilot and at 193 rows in each of 936 periods. The line has slope $\widehat\beta$. The forecast is read off at the accuracy on the real outcomes of the pilot (dotted), with its 95\% range.}
\label{fig:method}
\end{figure*}

For ridge regression, a formula relates pilot products to accuracy (\cref{app:formula}). To use the same information with trees and networks, we generate labels with the estimated signal and shock structure, then train the learner itself (\cref{alg:twins,fig:method}).

\begin{algorithm}[t]
\caption{Equal-difficulty twins}
\label{alg:twins}
\begin{algorithmic}[1]
\small
\STATE {\bfseries Input:} pilot $(x, y, t)$, learner, target inputs of $N$ rows in each of $W$ periods
\STATE \textbf{Measure.} Fit energies $\theta_k, \phi_k \ge 0$ for blocks $P_k$ of features: $\theta$ from products of outcomes from different periods, $\phi$ from products inside a period. The residual second moment estimates noise $\sigma^2$.
\FOR{each pair of draws}
\STATE \textbf{Draw} $F$ as the fitted signal plus or minus a Gaussian perturbation from the block model.
\STATE \textbf{Match.} Rescale the draws towards the estimated ridge-weighted signal energy.
\STATE \textbf{Generate} labels from $F$, shared Gaussian shocks $G_t$ and row noise $E$. Map the scaled sum to the pilot outcome distribution.
\STATE \textbf{Train} the learner on each twin. Use fitted conditional moments to compute each draw's target score $A$.
\STATE \textbf{Check.} Generate outcomes for the pilot's own rows with the same $F$. Let $S$ be the cross-validated accuracy on them.
\ENDFOR
\STATE \textbf{Output:} $R^2_{\rm pool}+\widehat\beta\,(S^*-\bar S)$. Pool the target moments before division. Average the slopes of $A$ on $S$ over sizes and clip to $[0,1]$. $S^*$ is the real pilot score.
\end{algorithmic}
\end{algorithm}

\textbf{Measure.} The blocks are motivated by \cref{prop:few}: a constant, the principal directions of the inputs in ranges (1--4, 5--16, 17--64, 65--256, \dots), and three blocks that keep only what a linear function cannot say: steps, products of two steps, and smooth random features. For each block, the mean product of outcomes from different periods is regressed on what every block would give. The fit penalises allocations above the outcome second moment. The use of pairs echoes the sibling-difference regression of \citet{haseman1972investigation}.

\textbf{Draw and match.} We draw a signal around a regularised fit to the pilot. We scale its random component towards a ridge-weighted energy at four times the pilot history, shrinking the fitted component if it already exceeds the target. Paired draws use opposite perturbations to cancel first-order simulation noise.

\textbf{Generate outcomes.} All rows of a period feel its new shock. If an outcome takes several periods to become known, neighbouring periods share a part of their shock, and that part is estimated too. Outcomes with heavy tails, bounds or few values bend a strong signal, and trees and networks can use the bend. The map $h$ builds this in, and we calibrate the strength of $F$ to preserve its linear contribution to the conditional mean (\cref{app:details}). When the target inputs are unavailable, we can simulate features from the pilot using the target calendar and row counts.

\textbf{Check.} The twins can be tested where the truth is known: inside the pilot. If the learner does better on the real outcomes than on the twins', some of that gap is luck and some will show at the target too. The twins themselves say how much: over the draws, $\widehat\beta$ is the slope of the accuracy at the target on the accuracy inside the pilot. This mirrors regression adjustment in approximate Bayesian computation \citep{beaumont2002approximate}, with the learner's own score as the summary statistic. \Cref{prop:check} in the appendix says what it gains and what it can cost.

\textbf{Range.} We combine variation across draws with uncertainty about the signal energy. Let $\tau$ be a plug-in standard error based on \cref{thm:price}. A local proportional approximation gives the following variance estimate:
\begin{equation}
\Var_{\text{draws}}\big(A - \widehat\beta S\big) + \big(\max(\bar A,0)\,\tau/\bar q\big)^2 ,
\label{eq:range}
\end{equation}
where $\bar q$ is the mean energy of the draws. We use normal quantiles to form intervals and assess coverage empirically (\cref{sec:exam}).

\textbf{Cost.} The learner is trained a few times at the target size, with labels that cost nothing. The first exam below, with 14 panels, three learners, nine sizes, eight pilots and all rivals, took 80 minutes on four CPU cores.

\begin{proposition}[Ideal posterior prediction]
\label[proposition]{prop:any}
Suppose the block model is correct with known parameters and new target periods conditionally independent of the pilot given $f$ and the inputs. For any learner and square-integrable score, the exact posterior predictive mean of the same score minimises mean squared prediction error given the pilot and target inputs.
\end{proposition}

This gives a benchmark for simulation. The algorithm estimates the block weights, approximates the conditional law and adjusts the draws. For fixed $f$, \cref{prop:fixed} relates the error of a bounded score to the accuracy of the simulated signal.

\section{Two Worlds as Data}
\label{sec:worlds}
Before the exams on real panels we test a discretisation of the pair in \cref{thm:ill} with $\eps = 10^{-3}$ using 300 directions whose eigenvalues span six decades, with 40\% of the variance signal and 10\% shared shock. A pilot has 300 periods with 10 rows. The learner is ridge regression with a penalty that falls like one over the number of rows. The targets have 1, 4 and 16 times the periods and again 10 rows in each, so the curve has one variable only, as the rules that extrapolate it would like. We drew 40 pilots from each world. The five rules are the first five of \cref{sec:exam}.

\begin{figure*}[t]
\centering
\includegraphics[width=\textwidth]{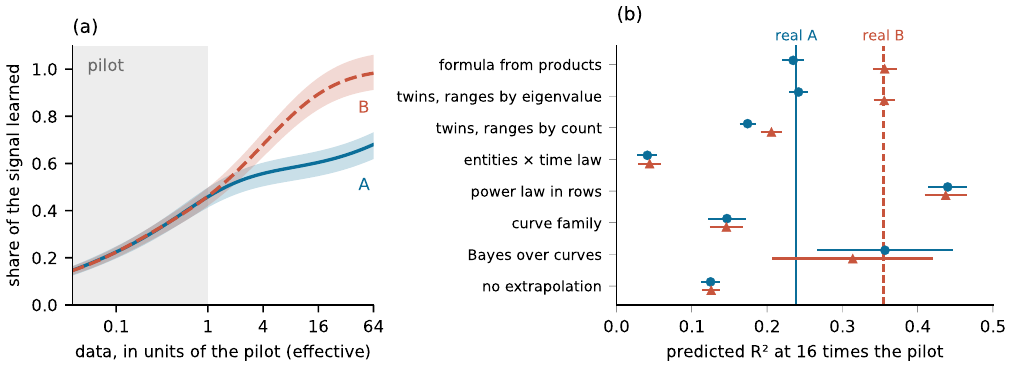}
\vskip -0.05in
\caption{The two worlds of \cref{thm:ill} as data. (a) Share of the signal that ridge regression has learned: truth (lines) and the estimate from products of different periods, mean and one standard deviation over 40 pilots (bands). (b) $R^2$ at sixteen times the pilot as predicted by each method in world A (circles) and world B (triangles), mean and one standard deviation. Vertical lines show the real values.}
\label{fig:worlds}
\end{figure*}

The real $R^2$ in worlds A and B is .15 and .14 at the size of the pilot, .21 and .26 at four times the periods, and .24 and .36 at sixteen times. \textbf{The five baselines miss the separation} (\cref{fig:worlds}b). At sixteen times the pilot, four of the five rules predict the same for both worlds, up to .003. The curve ensemble reverses their order. The mean error of the five is .11 to .25.

\textbf{The products see it.} \Cref{fig:worlds}a shows \cref{eq:Q} for all sizes. Its standard deviation grows slowly from .04 of the signal at the size of the pilot to .07 at 64 times. The closed formula for ridge regression from the same products (\cref{app:formula}) predicts .24 and .36, with a mean error of .013.

\textbf{Resolving the spectrum.} With blocks spanning at most a factor of four in eigenvalue, the twins predict .24 and .36. Their mean absolute error is .011, compared with .013 for the ridge formula. Grouping by rank instead puts almost four decades in one block and yields .17 and .21. The two partitions perform similarly on three development panels (\cref{app:worlds}).

\section{Two One-Time Exams}
\label{sec:exam}
\textbf{Design.} We developed the twins on fifteen panels disjoint from both evaluations. Separate tests of the ridge formula appear in \cref{app:earlier}.

\textbf{Panels.} No learner had been run on any of them. \emph{First exam}, 14 panels: rivers in Brazil, India and Switzerland, rain in Brazil and Germany, wind in the United States, air quality in Beijing and London, the load of database clusters, power meters of London households, sales of drug stores and of an online grocer, and stocks of Israel, Saudi Arabia and Brazil. \emph{Second exam}, 13 panels: rivers in Australia and along the Danube, groundwater in Germany, oxygen in rivers of the United States, rain in South Africa and Canada, wind in the Nordic countries, road traffic in Los Angeles, homes with heat pumps in Switzerland, sales of pasta, and stocks of Italy, Singapore and South Africa (sources in \cref{app:panels}). A period lasts from one hour to one week. The outcome always lies in the future, such as the log flow of a river in the second week ahead minus its mean over the last four weeks.

\textbf{Pilots and targets.} Each panel supplies eight random pilots of 300 periods and ten rows per period. We evaluate a $3\times3$ grid reaching 113 times the nominal pilot size. The reference $R^2$ uses up to 64 rolling blocks, each fitted on earlier periods. Pilots sample the entire panel and may include test rows. We therefore estimate the learning surface of the observed panel retrospectively. Preprocessing is shared across methods (\cref{app:panels}).

\textbf{Learners.} We use ridge, boosted trees \citep{ke2017lightgbm} and a two-hidden-layer network. The first exam uses four draws with a threshold correction and the second uses sixteen draws with the regression adjustment in \cref{alg:twins} (\cref{app:details}).

\textbf{Baselines.} Each learner is cross-validated at 12 sizes inside the pilot, with four repetitions of five-fold splits by period. We fit a first-order panel adaptation of \citet{ooi2025longer}, $a-b/W-c/(NW)$, a power law in row count $m$, the MMF4 curve $a-c/(1+bm^d)$ studied by \citet{yan2027beyond}, and a curve ensemble (weighted median of 6,000 fits). A fifth rule uses the largest observed size. We also adapt both APEx-GP models of \citet{harvey2023probabilistic} to $R^2$, with power-law and arctangent means.

\textbf{Scoring.} For each panel and learner we average absolute errors in predicted $R^2$ over pilots and sizes. We report the geometric mean of paired error ratios, resampling whole panels 4,000 times for percentile intervals. The prespecified criterion requires the upper endpoint of each 95\% interval to fall below one for all registered comparisons, five baselines in the first exam and seven in the second. The supplement includes the protocols, code and scores.

\begin{table*}[t]
\caption{Error ratios relative to each baseline, with 95\% panel bootstrap intervals. Won counts panels with a geometric mean ratio below one across learners. The transformer uses raw histories on six panels. In the final column, target features are simulated from the pilot. $^\dagger$Exploratory in the first exam, prespecified in the second.}
\label{tab:exam}
\centering\footnotesize\setlength\tabcolsep{3.5pt}
\begin{tabular}{@{}lcccccccc@{}}
\toprule
 & \multicolumn{2}{c}{Three learners (panels)} & \multicolumn{4}{c}{Both exams, 27 panels} & Third run & First exam \\
\cmidrule(lr){2-3}\cmidrule(lr){4-7}\cmidrule(lr){8-8}\cmidrule(l){9-9}
Rival & First (14) & Second (13) & Won & Ridge & Trees & Network & Transformer & Simulated $X$ \\
\midrule
Entities $\times$ time law & .55 [.45, .67] & .52 [.43, .63] & 26 & .82 [.73, .92] & .46 [.34, .61] & .41 [.36, .48] & .21 [.10, .49] & .62 [.49, .75] \\
Power law in rows & .55 [.47, .64] & .54 [.48, .61] & 27 & .68 [.60, .76] & .51 [.42, .62] & .48 [.41, .55] & .16 [.10, .26] & .62 [.53, .71] \\
MMF4 & .57 [.50, .66] & .56 [.49, .63] & 27 & .75 [.67, .83] & .53 [.45, .61] & .46 [.39, .53] & .38 [.31, .48] & .64 [.57, .72] \\
Curve ensemble & .51 [.43, .59] & .52 [.45, .60] & 27 & .65 [.55, .76] & .43 [.36, .51] & .49 [.41, .57] & .18 [.10, .30] & .57 [.49, .66] \\
No extrapolation & .49 [.42, .58] & .46 [.38, .55] & 27 & .58 [.49, .68] & .46 [.37, .55] & .41 [.35, .47] & .31 [.21, .45] & .55 [.47, .64] \\
APEx-GP, power law$^\dagger$ & .56 [.48, .64] & .56 [.47, .64] & 27 & .73 [.64, .81] & .49 [.42, .57] & .49 [.41, .58] & .15 [.09, .26] & .63 [.55, .71] \\
APEx-GP, arctan$^\dagger$ & .59 [.50, .67] & .56 [.49, .63] & 27 & .78 [.69, .86] & .49 [.40, .61] & .49 [.41, .58] & .31 [.20, .46] & .65 [.58, .74] \\
\bottomrule
\end{tabular}
\end{table*}

\begin{figure*}[t]
\centering
\includegraphics[width=\textwidth]{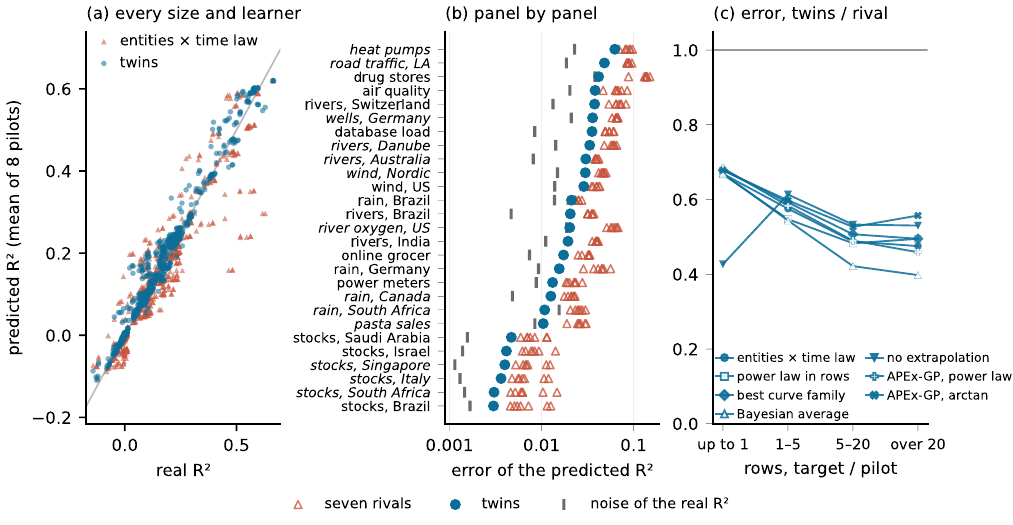}
\vskip -0.05in
\caption{Both exams. (a) Predicted against real $R^2$ for every size, panel and learner. (b) Error on every panel, geometric mean over the learners (italics: second exam). (c) Error of the twins divided by that of each rival, by distance of the target. Curve family denotes MMF4 and Bayes denotes the curve ensemble.}
\label{fig:exam}
\end{figure*}

\textbf{Both exams met the criterion.} Across the 27 panels, the twins have lower error on all 27 against six baselines and on 26 against the seventh (\cref{tab:exam,fig:exam}). Mean absolute error is .023 in $R^2$ units, compared with .040 to .049 for the baselines. The gain is largest for trees and networks. For ridge, the entities $\times$ time law comes closest. Simulating target features also meets the first exam's criterion. The prespecified ratios stay at or below .64 when any one source category is omitted.

\textbf{Distance.} Against MMF4, the error ratio is .68 for targets no larger than the pilot and about .5 beyond five times its row count (\cref{fig:exam}c).

\textbf{Choosing the model.} At each size we take the learner with the highest predicted $R^2$. The twins name the best of the three in 75\% of the cases and lose .0020 of $R^2$ on average. The best rival names it in 67\% and loses .0033. Always taking the same learner loses .0059 or more.

\textbf{Choosing between history and entities.} We compare adjacent moves along the two axes of the grid, typically a fourfold increase along either axis. In this exploratory comparison the absolute difference in $R^2$ averages .034. The twins predict the difference within .017 on average, versus .028 for the panel law. Pooled over both exams they identify the better option in 90\% of cases, versus 87\% for the law or always choosing more periods.

\textbf{A transformer on raw histories.} The learners so far read lags and window means that we chose. A third run, using \cref{alg:twins} with eight draws, takes a small transformer that reads the last 64 values of every series, on six panels from the second exam. In small samples it is worse than a constant forecast on five of them, and such a curve is hard to continue. The error of the twins is .15 to .38 of that of the rivals (\cref{tab:exam}).

\textbf{Other pilots, tuned learners.} Again with frozen rules, the panels of the first exam get pilots of 100 or 600 periods with 10 rows, or of 300 periods with 3 or 30 rows. At each of the four sizes the twins pass against all seven rivals, with ratios from .37 to .64 (\cref{tab:sizes}). The lead is smallest with 30 rows a period, where the pilot's own curve reaches further. With 100 periods the twins attain mean error .029, compared with .033 for the best baseline using 600 periods (geometric means .024 and .021). The learners so far have fixed settings. When ridge regression and trees tune themselves on part of their training data, the ratios are .53 to .66 (\cref{app:runs}).

\textbf{Prediction intervals.} We specified \cref{eq:range} using the second exam and fixed it for both follow-ups. At nominal 80\% and 95\%, coverage was 80\% and 91\% over all four raw-history learners (76\% and 87\% for the transformer alone), and 77\% and 89\% across the four alternative pilot sizes. For the latter, APEx-GP achieved 37--43\% coverage at 95\%. The twins roughly halved its continuous ranked probability score (\cref{app:runs}).

\section{What Carries the Result}
\label{sec:parts}
\begin{table}[t]
\caption{Full method versus variants on the first 14 panels. Ratios below one favour the full method. The first four variants use two draws without the self-check, versus four draws with it. Asterisks mark follow-up comparisons.}
\label{tab:parts}
\centering\small
\begin{tabular}{@{}lcc@{}}
\toprule
Variant & Ratio & Panels won \\
\midrule
Without the matching step* & .83 [.72, .96] & 11 of 14 \\
Fitted function alone* & .84 [.71, 1.01] & 10 of 14 \\
Blind to periods & .69 [.52, .88] & 9 of 14 \\
Own fit plus noise & .56 [.45, .67] & 13 of 14 \\
Inputs made from the pilot & .90 [.79, 1.01] & 8 of 14 \\
Without the self-check & 1.02 [.98, 1.08] & 4 of 14 \\
\bottomrule
\end{tabular}
\end{table}

\textbf{Matching and simulation budget.} The full method has .83 times the error of unmatched draws (\cref{tab:parts}), with ratios of .77 for ridge, .85 for trees and .87 for networks. The fitted function alone gives a similar comparison, with a wider interval.

\textbf{Simulation and the ridge formula.} For ridge regression the closed formula turns the same products into the surface directly (\cref{app:formula}). On the panels of the first exam its error is .97 [.87, 1.08] of that of the twins, which also work for learners without a formula.

\textbf{Shared shocks matter where they are strong.} ``Blind to periods'' treats every row as a period of its own. It counts the shocks as signal and promises too much: on rivers in India and Switzerland, on rain, wind and air quality it makes 1.7 to 5 times the error. Where the pilot shows no shared shock it is as good or better. With sixteen draws and no self-check on either side in the second exam, the ratio is .81 [.68, .94].

\textbf{A fitted model is not a twin.} Our parametric bootstrap uses the pilot fit as $f$, a regression analogue of imputation without the bias correction of \citet{laber2016imputation}. At the largest size it underestimates $R^2$ by .03 for ridge and trees and by .14 for the network.

\textbf{The self-check} has little effect on average in either exam.

\section{Related Work}
\textbf{Learning curves.} \citet{viering2023shape} survey their shapes. \citet{adriaensen2023efficient} extrapolate over training epochs and \citet{yan2027beyond} over sample sizes. \citet{mahmood2022optimizing} use curves to plan data collection. \citet{johnson2018predicting} and \citet{harvey2023probabilistic} predict performance from pilots. \citet{ooi2025longer} model the roles of participant count and scan time. We ask what information about the target lies in the labelled rows beyond the observed curve.

\textbf{Estimating signal.} \citet{dicker2014variance,janson2017eigenprism,verzelen2018adaptive,kong2018estimating} study variance components, explained variation or optimal linear prediction error for independent observations. We use period-level products to estimate how much of the signal a specified learner can recover at a given size.

\textbf{Theory of kernel learning curves.} \citet{loureiro2021learning} study teacher--student models, \citet{atanasov2025risk} derive ridge risk with correlated samples, and \citet{karkada2026predicting} predict kernel curves from empirical data statistics. We estimate separate contributions from pairs within and across periods and use them to simulate training for nonlinear learners.

\textbf{Symmetry of learners.} \citet{ng2004feature} and \citet{li2021why} use blindness to rotations to show what such learners cannot do with few data, and \citet{abbe2022nonuniversality} derive limits on weak learning by equivariant noisy gradient descent. \Cref{thm:blind} uses it to say when two tasks are equally hard at every size.

\textbf{Simulation for sample size.} \citet{shamsutdinova2026sample} simulate from specified generators and \citet{laber2016imputation} impute classification data from a fitted distribution. The twins estimate the signal and shock structure from pilot pairs.

\textbf{Ill-posed continuation.} \citet{grabovsky2021feasibility} bound extrapolation error for permittivity and conjecture a precise power law. \citet{brown2024feasibility} derive a power law for completely monotone functions. Our exponent concerns the squared ridge filter under uniform error, with a construction using two equal-mass positive spectra. \Cref{thm:price}(c) uses the mixture argument of \citet{baraud2002nonasymptotic}.

\section{Limits and Conclusion}
The theory identifies conditions under which pairwise moments or group energies determine prediction risk. The experiments show that the same information is useful for trees and networks trained with Adam. Performance depends on the stability of the signal and its representation in the feature blocks. The simulations require training at the target size and access to features suitable for the learner. \Cref{app:beyond} examines these conditions on grouped text and images.

A pilot records both the accuracy a learner has reached and how outcomes vary together. Using the second source of information to simulate larger training sets roughly halves the error of predicting the learning surface in our two panel evaluations.

\section*{Impact Statement}
Estimates of learning surfaces can help prioritise data collection. An overly optimistic estimate could justify unnecessary collection, especially when the target population changes. We report empirical interval coverage so that users can judge the uncertainty in these estimates.

\section*{AI Disclosure Statement}
The authors identified the research problem, proposed the central idea, designed the algorithm and refined it in light of the experimental results. They used Codex and Claude to assist with the literature search, code implementation, experiment execution and manuscript revision. This assistance included drafting and checking mathematical arguments, analysing experimental outputs and editing the text. The authors reviewed the manuscript, code and results and take responsibility for the work. The twins are generated by the statistical model described in the paper.

\newpage
\appendix
\onecolumn
\section{Proofs}
\label{app:proofs}

\subsection{\Cref{thm:pairs} and \cref{cor:numbers}}
\begin{proof}[Proof of \cref{thm:pairs}]
Condition on the inputs and on the learner's own random numbers. The forecast at $x_0$ is $\sum_a w_ay_a$ over the training rows, and the test period lies outside the training periods. The squared error is
\[
y_0^2 - 2\sum_a w_a\,y_0y_a + \sum_{a,b}w_aw_b\,y_ay_b .
\]
Every product joins two rows of different periods, two rows of one period, or a row with itself. Taking expectations leaves the three functions of the theorem, linearly, and nothing else.
\end{proof}
\begin{proof}[Proof of \cref{cor:numbers}]
If $M = \sum_k a_kQ_k$ then $\E\langle F, MF\rangle = \sum_ka_k\langle f, Q_kf\rangle = \langle f, Mf\rangle$. If $\|M - M'\|\le\delta$ with $M'$ in the span, the two sides change by at most $\delta\,\E\|F\|^2$ and $\delta\|f\|^2$.
\end{proof}

\begin{proof}[Proof of \cref{prop:few}]
With $\tau = \log(s/k)$ the filter $(k/(s+k))^2$ is $g(\tau) = (1+e^\tau)^{-2}$, and $|g'(\tau)| = 2e^\tau/(1+e^\tau)^3$ is largest at $e^\tau = \frac12$, where it is $\frac8{27}$. Inside a range $g$ therefore varies by at most $\frac8{27}\log\rho$, whatever $k$ is. Two sets of weights $\ge0$ with the same sum $E_r$ in range $r$ give sums of $g$ that differ by at most $\frac8{27}\log\rho\cdot E_r$, and $\sum_rE_r\le1$.
\end{proof}
The energy of a range is itself a product of different periods, \cref{eq:Q} with $D = \operatorname{diag}(1/s_j)$ on the range and $0$ elsewhere, so \cref{thm:price} gives its price: for $V\preceq wS$ a standard deviation of at most $\sqrt2\,w\sqrt{m_r}/\sqrt{T(T-1)}+2\sqrt{wE_r/T}$ for a range of $m_r$ directions with energy $E_r$.

\textbf{Why both types of pairs matter.} Consider independent Gaussian period intercepts of variance $p$ and independent Gaussian row noise of variance $q$. One observation per period has the same law as independent noise of variance $p+q$, but the risks of a sample-mean predictor differ by $p(1-1/N)/W$ at target size $(N,W)$. With only one period, a Gaussian intercept common to all periods has the same pilot law as an independent intercept of the same variance resampled each period.

\textbf{Learners that are not linear.} If the forecast is a polynomial of degree $d\ge1$ in the training labels, the same expansion has products of at most $2d$ training labels, or of $y_0$ with $d$ of them. The surface then depends on products of up to $2d$ labels. The twins estimate pair moments and use the fitted model to supply higher moments.

\subsection{\Cref{thm:ill}}
\begin{proof}[Proof of part (a)]
Rescale $s$ and $k$ by $k_0$ so that $k_0 = 1$ and $L = \log(1/\eps)$. For $w$ in the plane without $(-\infty, 0]$ and $[1, \infty)$ write $w = \sin^2\theta$ with $0 < \operatorname{Re}\theta < \pi/2$, and define
\[
G(w) = 2e^{-L}\cosh\!\big(L(1-2\theta/\pi)\big),\qquad H(w) = \frac{\sqrt w}{(1+\sqrt w)^2}.
\]
The two inverse branches across the ray are $\theta$ and $\pi-\theta$. Evenness of $\cosh$ makes $G$ single-valued there and removes the square-root singularity at $1$. There $\theta = \pi/2 + iv$, so $|G|\le2\eps$, and $H\le1/4$. Hence $|GH|\le\eps/2$ on $[1,\infty)$. At $w = 1/M$ we have $\theta = \arcsin M^{-1/2} = \frac\pi2\gamma(M)$, so $G\ge e^{-L}e^{L(1-\gamma(M))} = \eps^{\gamma(M)}$. On the two sides of the cut $\theta = \pm iv$, so $|G|\le2$ and $|H(-v)| = \sqrt v/(1+v)$. Now put
\[
\Phi(w) = \int_w^\infty\frac{G(v)H(v)}{v^2}\,dv = \int_0^\infty\frac{\rho(s)}{s+w}\,ds,\qquad \rho(s) = -\frac1\pi\operatorname{Im}\Phi(-s+i0).
\]
$\Phi$ is analytic off $(-\infty,0]$, of order $|w|^{-1/2}$ at $0$ and $|w|^{-3/2}$ at infinity, so Cauchy's formula gives the second equality. Differentiating,
\[
\int_0^\infty\frac{w^2}{(s+w)^2}\,\rho(s)\,ds = -w^2\,\Phi'(w) = G(w)H(w).
\]
The total variation of $\rho$ is at most $\frac1\pi\int_0^\infty\int_s^\infty\frac{2\sqrt v}{1+v}\,v^{-2}\,dv\,ds = \frac2\pi\int_0^\infty\frac{v^{-1/2}}{1+v}\,dv = 2$, whatever $L$ is. The integral of $\rho$ is the limit of $w\Phi(w)$ at infinity, which is $0$. The positive and the negative part of $\rho$ are the spectra $s_jb_j^2$ of the two signals. Their sizes are equal and at most $1$, and their curves differ by exactly $GH$, which at $1/M$ is at least $\eps^{\gamma(M)}H(1/M)$ with $H(1/M) = \sqrt M/(1+\sqrt M)^2$. In fact $G(1/M)=\eps^{\gamma(M)}+\eps^{2-\gamma(M)}$. Multiply both measures by the same factor slightly below one, leaving strict slack at the target and on the observed ray. Move the two tails of each measure to the endpoints of a compact interval in $(0,\infty)$ and discretise its interior on a log grid. The uniform error is bounded by the discarded tail mass plus $8/27$ times the log mesh width by \cref{prop:few}'s derivative bound. Both can be made arbitrarily small while preserving equal mass.
\end{proof}
\begin{proof}[Proof of part (b)]
Let $F$ be the difference of the two curves, so $|F|\le\eps m$ on $[1,\infty)$. $F$ is analytic off $(-\infty,0]$. For $w$ at angle $\varphi$, $|w/(s+w)|\le1/\sin(\max(|\varphi|,\pi/2))$, so each curve is at most $m/\sin^2\delta$ and $|F|\le 2m/\sin^2\delta$ in the sector $|\varphi|<\pi-\delta$ with $\delta<\pi/2$. The two-constants theorem in this sector without $[1,\infty)$ gives
\[
|F(1/M)|\le(\eps m)^h\Big(\frac{2m}{\sin^2\delta}\Big)^{1-h},
\]
where $h$ is the harmonic measure of $[1,\infty)$ seen from $1/M$. The map $w\mapsto w^p$ with $p = \pi/(\pi-\delta)$ takes the sector to the slit plane, so $h = \gamma(M^p)\ge\gamma(M)-c_M\delta$. Choose $\delta = 1/(1+\log\frac1\eps)$. Then $\eps^{-c_M\delta}\le e^{c_M}$, and $1/\sin^2\delta\le(\pi/2)^2(1+\log\frac1\eps)^2$.
\end{proof}

\subsection{\Cref{thm:price}}
\begin{proof}
\emph{(a)} Write $c_t = u+v_t$. Then
\[
\widehat A = u^\top Du + \frac2T\sum_tu^\top Dv_t + \frac1{T(T-1)}\sum_{s\ne t}v_s^\top Dv_t .
\]
The two random sums are uncorrelated and have mean zero. The first has variance $4u^\top DVDu/T$. For independent $v_s, v_t$ we have $\E(v_s^\top Dv_t)^2 = \tr(DVDV)$, and each unordered pair occurs twice, which gives $2\tr(DVDV)/(T(T-1))$.
Also $u^\top D_ku = \sum_js_j^2b_j^2(s_j+2k)/(s_j+k)^2 = \sum_js_jb_j^2\big[1-k^2/(s_j+k)^2\big] = A(k)$.

\emph{(b)} Let $a_j = s_j/(s_j+k)$, so that $d_js_j = s_j(s_j+2k)/(s_j+k)^2 = a_j(2-a_j)\le\min(1, 2a_j)$. If $V\preceq wS$, then $\tr(DVDV)\le w^2\tr(DSDS) = w^2\sum_j(d_js_j)^2\le4w^2\df(k)$, and $u^\top DVDu\le w\sum_ju_j^2d_j\,(d_js_j)\le w\,u^\top Du = wA(k)$. Insert both in (a) and use $\sqrt{a+b}\le\sqrt a+\sqrt b$.

\emph{(c), weak signals.} Whiten by $V^{-1/2}$ and diagonalise $V^{1/2}DV^{1/2}$, denoting the transformed mean again by $u$ and the eigenvalues by $d_j$. Put $r = \sqrt{2\log2}\,\sqrt{\tr(DVDV)}/T$. Compare $u = 0$ with $u_j = \pm\tau_j$, signs drawn at random, $\tau_j^2 = r\,d_j/\sum_id_i^2$. Then $A=\sum_jd_j u_j^2=r$ for every choice of signs. The likelihood ratio of the mixture has second moment $\prod_j\cosh(T\tau_j^2)\le\exp\big(T^2\sum_j\tau_j^4/2\big) = \exp\big(T^2r^2/(2\sum_jd_j^2)\big) = 2$, so the $\chi^2$ distance is at most $1$ and the total variation distance at most $1/2$. An error below $r/2$ under both would tell them apart, so under one of the two the error is at least $r/2$ with probability at least $\frac12(1-\frac12) = \frac14$.

\emph{(c), strong signals.} Fix $u$ with $q = u^\top DVDu > 0$ and compare it with $u+h$, $h = VDu/\sqrt{Tq}$. The Kullback--Leibler divergence between the two laws of $(c_1,\dots,c_T)$ is $\frac T2h^\top V^{-1}h = \frac12$, so by Pinsker's inequality the total variation distance is at most $1/2$. The values of $A$ differ by $2u^\top Dh+h^\top Dh\ge2\sqrt{q/T}$. As before, under one of the two the error is at least $\sqrt{q/T}$ with probability at least $1/4$.
\end{proof}

\subsection{\Cref{thm:blind}}
\begin{proof}
Let $b$ and $b'$ have the same energy in every group. By invariance the second moment of the inputs is a multiple of the identity in each group, so $b$ and $b'$ have the same norm there, and $b' = Ob$ for some $O\in\mathcal G$. Take the inputs $x$, shocks $c_t$ and noise $e$ of a world with signal $b$, and put $x' = Ox$ and $c_t' = Oc_t$ for all rows and periods, training and test. The world made of $x'$, $c'$, $e$ and the signal $b'$ has inputs, shocks and noise of the right law, by invariance. Its outcomes are $h(b'^\top x'+c_t'^\top x',e) = h(b^\top x+c_t^\top x,e)$, the same numbers as in the first world. The learner sees the inputs $Ox$ with the same outcomes and is asked at $Ox_0$. Being blind, it gives forecasts of the same law, given the data. Forecasts and test outcomes therefore have the same joint law in both worlds, and so has the accuracy.
\end{proof}
The proof uses nothing about $h$ and the learner beyond the two symmetries. It holds for every measure of accuracy, for instance the error rate or the log loss. For the linear signal and distinct group variances, the population ridge bias identifies the group energies: the curves $k\mapsto(k/(s+k))^2$ for different $s$ are linearly independent, so by \cref{eq:B} the curve of ridge regression alone tells any two sets of energies apart.

\textbf{Other learners.} Let $O$ be drawn uniformly from $\mathcal G$ and let the signal be $Ob$. Its law depends on the energies alone, so for every learner, blind or not, the mean accuracy over such functions depends on the energies alone. This is what the twins aim at when the learner is not blind.

\textbf{Which learners are blind.} Ridge and kernel methods with kernels of $x^\top x'$ and $|x-x'|$, and nearest neighbours, because $O$ changes none of these. For a network whose first layer computes $Ax+a$, the forecast from weights $A$ on inputs $Ox$ is that from $AO$ on $x$. If the entries of $A$ are i.i.d. centred Gaussian variables independent of the remaining initialisation, $AO$ has the law of $A$. The gradient with respect to $AO$ is the gradient with respect to $A$ times $O$, and the same holds for momentum and weight decay, so the two runs stay each other's image at every step \citep{li2021why}. Adam rescales first moments of gradients by coordinatewise root second moments plus a stabiliser \citep{kingma2015adam}. This need not commute with $O$. Trees split on coordinates.

\subsection{\Cref{prop:any} and the self-check}
\begin{proof}[Proof of \cref{prop:any}]
Condition on the pilot and all inputs. Integrate over the posterior law of $f$, followed by the law of the new shocks, noise and learner randomisation given $f$ and the inputs. By conditional independence this gives the conditional law of the target score $Z$. For any predictor $d$ based on the conditioning information $\mathcal I$, $\E[(Z-d)^2\mid\mathcal I]=\Var(Z\mid\mathcal I)+(\E[Z\mid\mathcal I]-d)^2$, proving the result.
\end{proof}

\begin{proposition}[A fixed function]
\label[proposition]{prop:fixed}
Fix $f$ and the target design. Conditional on $F$, suppose the twin and real training labels have Gaussian laws with means $F$ and $f$ evaluated on the design and common covariance $\Sigma\succeq\sigma^2 I$, $\sigma>0$. For any learner evaluated against $f$ with the same score in $[0,1]$, the expected scores differ by at most $\frac12\sqrt{NW\,\E\|F-f\|^2/\sigma^2}$, with the squared norm averaged over the $NW$ design rows.
\end{proposition}
\begin{proof}
Given the inputs and $F$, both training sets are normal with the same covariance, which is at least $\sigma^2$ times the identity, and their means differ by $F-f$ at the $NW$ rows. The Kullback--Leibler divergence is at most $\sum(F-f)^2/(2\sigma^2)$. Pinsker's inequality bounds the total variation distance by $\frac12\sqrt{\sum(F-f)^2/\sigma^2}$, and Jensen's inequality gives the bound. A score in $[0,1]$ changes by at most the total variation distance.
\end{proof}

\begin{proposition}[What a gap inside the pilot is worth]
\label[proposition]{prop:check}
For a fixed weight $w$ and positive finite score variances, let $A$ be the accuracy of the learner on a twin at the target size and $S$ its cross-validated accuracy on a twin of the pilot, both with the same drawn function, with means $a$ and $s$, correlation $r$ and $\beta = \operatorname{Cov}(A,S)/\Var(S)$. Let the real pair $(A^*,S^*)$ have the same covariances and the means $a+\delta_A$ and $s+\delta_S$. Then the forecast $a+w\,(S^*-s)$ has the mean squared error
\[
(1-r^2)\Var(A)+(w-\beta)^2\Var(S)+(\delta_A-w\,\delta_S)^2 .
\]
If the twins are right, $\beta$ is the best weight. If they are wrong inside the pilot only, the forecast with $w=\beta$ is off by $|\beta\delta_S|$. For $\delta_A\ne0$ the adjusted forecast has smaller absolute bias than the unadjusted one if and only if $0<\beta\,\delta_S/\delta_A<2$.
\end{proposition}
\begin{proof}
The error is $(A^*-a-\delta_A)-w(S^*-s-\delta_S)+\delta_A-w\,\delta_S$. The first two terms have mean zero and together the variance $\Var(A)-2w\beta\Var(S)+w^2\Var(S) = (1-r^2)\Var(A)+(w-\beta)^2\Var(S)$. The last claim compares $|\delta_A-\beta\delta_S|$ with $|\delta_A|$.
\end{proof}

\section{Details of the Algorithm and the Learners}
\label{app:details}
\begin{itemize}
\setlength\itemsep{1pt}
\item \textbf{Experimental settings.} \Cref{alg:twins} describes the second panel exam. Brackets specify the first exam's settings. The two grouped text and image studies use the same blocks as the second panel exam, with the covariance choices given below.
\item \textbf{Blocks.} A constant; principal directions 1--4, 5--16, 17--64, 65--256 and so on, each range one block [the linear directions with weights $(s/(s+\kappa))^2$ for $\kappa = .03, .3, 3$]; 120 steps; 200 products of two steps; 120 random cosines. A step cuts a random input at the value of a random pilot row. The nonlinear features are replaced by their residuals from a linear regression on the inputs. The energy of a range is estimated with equal weights for its directions, and drawn with weights that fall like their eigenvalues. Second moments are taken over the pilot and 5,000 unlabelled inputs of the target [over the pilot].
\item \textbf{Weights of the blocks.} We fit nonnegative signal weights $\theta$ by least squares on cross-period moments scaled by their null standard errors. For the shock weights $\phi$ we use within-period pairs after subtracting the fitted signal contribution. We penalise excess over the outcome second moment and select the shock subset by adding two per block to the residual sum of squares [all blocks, no excess penalty]. The row noise variance has a floor of 2\% of the outcome second moment.
\item \textbf{Function given the pilot.} In block coordinates we model the pilot mean of $xy$ as $c=Sb+\text{error}$, where $S$ is the empirical second moment. Let $O$ be the error covariance implied by the fitted shocks and noise. The pooled fit uses $S\,\tr(O)/\tr(S)$, preserving the trace while weighting directions as in a pooled regression [structured fit using $O$]. The first grouped text and image study uses the structured fit and the second the pooled fit.
\item \textbf{Matching.} The expected ridge-weighted energy at four times the pilot history targets the mean of \cref{eq:Q}, in the features of the blocks, and the energy that the draws have by themselves, each weighted by one over its variance [set to \cref{eq:Q}]. The random scale is clipped to $[0,2]$. If the fitted component exceeds the target, its scale is reduced.
\item \textbf{The map $h$.} [None: outcomes are $F+G_t+E$.] Let $Z = bF+aG_t+cE'$ with $E'$ standard normal and $c$ such that $Z$ has variance 1. Then $Y$ is the quantile of the pilot's outcomes at the rank of $Z$. Bisection targets a value of $b$ for which the regression of $\E[Y\,|\,x]$ on $F$ has slope 1, and $a = b$, or smaller if signal and shock together are more than such outcomes can hold. We approximate conditional moments by numerical integration with an average shock variance. For this approximation $m(F)$, if $\E[z_j\mid F]$ is affine (for example, linear $F$ with elliptical inputs) and the fitted slope is one, iterated expectation gives $\operatorname{Cov}(m(F),z_j)=\operatorname{Cov}(F,z_j)$.
\item \textbf{Overlapping outcomes.} If an outcome is known only after $g$ steps, shocks of periods $h<g$ steps apart share the part $m(1-h/g)$ of their variance. The share $m$ comes from products of residuals $h$ steps apart.
\item \textbf{Simulated target inputs.} A made period is the mean of the pilot period nearest in time, plus random mixtures of the deviations inside that period and of the deviations of all periods. Products of two halves of the pilot's periods set the shares. We retain the target calendar and row counts.
\item \textbf{Learning sets.} Sixteen functions are drawn for each pilot, in eight pairs [four, not in pairs]. Ridge regression is trained on 8 to 32 learning sets for each size. Trees and networks are trained on a few of them, and the ridge results on the same sets remove most of the luck of the draw. Small networks get more sets, because their training is noisy.
\item \textbf{Self-check.} Five folds of periods, once on each twin and repeated four times on the real outcomes. The slope $\widehat\beta$ is a mean over the target sizes and lies between 0 and 1. It uses the draws of one pilot only. [Sixteen other draws, and $\max(0,1-2v/d^2)$ in place of $\widehat\beta$, where $d=S^*-\bar S$ and $v$ is the sample variance of the simulated pilot scores times $1+1/16$.] For target predictions we pool $\overline{\hat y y}$, $\overline{\hat y^2}$ and $\overline{y^2}$ over draws before taking their ratio $(2\overline{\hat y y}-\overline{\hat y^2})/\overline{y^2}$. Slopes and interval widths use individual draw scores.
\item \textbf{Interval calculation.} In the fitted signal coordinates let $\widehat V$ be the sample covariance of period summaries, $\bar c$ their mean and $D$ the ridge energy weights. With $v_0=2\tr(D\widehat V D\widehat V)/T^2$, we use $\tau^2=\max\{v_0,4\bar c^\top D\widehat V D\bar c/T-v_0\}$. For $\bar q\le10^{-9}$ the multiplier of $\tau$ in \cref{eq:range} defaults to the reciprocal pilot second moment (one if nonpositive).
\item \textbf{Learners.} Ridge regression with penalty $.3$ on standardised inputs. LightGBM with 100 trees of up to 8 leaves each, learning rate $.05$, a minimum of $\max(20,\lfloor m/100\rfloor)$ rows a leaf for $m$ training rows, 30\% of the features and 70\% of the rows a tree. A network with two hidden layers of 32 rectified linear units, trained with Adam \citep{kingma2015adam} with $(\beta_1,\beta_2)=(.9,.99)$, batches of 256, three epochs but at least 60 and at most 300 steps, and a cosine schedule from $10^{-3}$. In the registered network, each update includes a multiplicative factor $1+\eta$ on weight matrices at step size $\eta$, common to the reference learner and all methods. A separate evaluation with standard decoupled weight decay and sixteen draws on all 27 panels gives error ratios .37--.44 against the seven baselines.
\item \textbf{Baselines.} For the main pilots we cross-validate at 2, 5 and 10 rows per period and one eighth, one quarter, one half and all of the training periods. MMF4 was the best of three parametric baselines in \citet{yan2027beyond}. Our curve ensemble fits level and nonnegative gain to 6,000 shapes from four families (power, inverse logarithm, stretched exponential and MMF4), then takes a weighted median with weights proportional to $(\mathrm{RSS}+10^{-12})^{-(r-2)/2}$ for $r$ distinct sample sizes. The two APEx-GP adaptations use 24 starts of L-BFGS-B and a ceiling of one.
\item \textbf{Independent rows (\cref{tab:iid}).} Four pilots of 1,000 rows a table, no periods. Directions in which the pilot hardly varies are cut at 1\% of the mean eigenvalue.
\end{itemize}

\section{The Closed Formula for Ridge Regression}
\label{app:formula}
In the coordinates of \cref{eq:B} let $z_j = x_j/\sqrt{s_j}$. Let $G_j$, $P_j$ and $D_j$ be the mean product of $z_jy$ with itself over rows of different periods, over different rows of one period, and over the same row. These are the three functions of \cref{thm:pairs}, seen direction by direction. For $N$ rows in each of $W$ periods and penalty $\lambda$ let $\rho\in[0,1]$ measure how alike the rows of one period are as the learner sees them,
\[
m = \frac{W}{\rho+(1-\rho)/N},\qquad \kappa = \lambda+\frac\kappa m\sum_ja_j,\qquad a_j = \frac{s_j}{s_j+\kappa}.
\]
The expected squared error is then approximately
\[
\E y^2-2\sum_ja_jG_j+\sum_ja_j^2\left[\Big(1-\frac1W\Big)G_j+\frac1W\Big(P_j+\frac{D_j-P_j}{N}\,\Big(1-\frac1m\sum_ia_i^2\Big)^{-1}\Big)\right].
\]
The formulas for $\kappa$ and for the last factor are the usual deterministic equivalent of ridge regression. The program adds three refinements: products are taken around a ridge estimate from other periods of the pilot, which lowers their noise; rows of unequal length get their own leverage; and $G_j$ may depend on the distance between the periods. The formula in \cref{sec:worlds} is without the last one. On the panels of the first exam its error is .97 [.87, 1.08] of that of the twins with it and 1.03 [.91, 1.17] without it, and .82 [.71, .93] and .86 [.74, .99] of that of the entities $\times$ time law. This is a supplementary comparison.

\section{The Two Worlds}
\label{app:worlds}
\textbf{Setup.} The spectra are the positive and the negative part of $\rho$ in the proof of \cref{thm:ill} with $\eps = 10^{-3}$, moved to 300 eigenvalues that are equally spaced on a logarithmic scale from $10^{-3}k_0$ to $10^3k_0$. Inputs are normal, the signs of the coefficients are random, and the shock of a period is a random linear function that weighs all directions equally. The variance of the outcome is 1, with .4 signal, .1 shock and .5 noise. The penalty is $k_0$ at the size of the pilot, 3,000 rows, and falls like one over the number of rows. The $R^2$ of a fit is computed exactly from its coefficients. The rules that extrapolate see the cross-validated curve of \cref{app:details}. The twins use the linear blocks only.

\textbf{Results.} \Cref{tab:worlds} gives all sizes.

\begin{table}[ht]
\caption{Two worlds: real and predicted $R^2$, mean (standard deviation) over 40 pilots.}
\label{tab:worlds}
\centering\small
\begin{tabular}{@{}lcccccc@{}}
\toprule
& \multicolumn{2}{c}{Size of the pilot} & \multicolumn{2}{c}{4 times} & \multicolumn{2}{c}{16 times} \\
& A & B & A & B & A & B \\
\midrule
Real & .146 (.004) & .144 (.005) & .212 (.001) & .261 (.003) & .239 (.000) & .355 (.001) \\
Formula from products & .143 (.013) & .148 (.012) & .209 (.014) & .261 (.014) & .235 (.014) & .356 (.016) \\
Twins, ranges by eigenvalue & .146 (.010) & .150 (.011) & .213 (.012) & .264 (.012) & .242 (.012) & .356 (.014) \\
Twins, ranges by count & .112 (.010) & .154 (.014) & .154 (.010) & .193 (.014) & .174 (.011) & .206 (.014) \\
Twins, one scale & .129 (.011) & .158 (.011) & .184 (.012) & .227 (.013) & .201 (.012) & .266 (.014) \\
Entities $\times$ time law & .016 (.012) & .019 (.014) & .036 (.013) & .039 (.015) & .041 (.013) & .044 (.015) \\
Power law in rows & .182 (.015) & .182 (.016) & .333 (.021) & .331 (.023) & .440 (.026) & .437 (.028) \\
MMF4 & .122 (.016) & .122 (.015) & .143 (.023) & .143 (.020) & .147 (.025) & .146 (.022) \\
Curve ensemble & .163 (.018) & .157 (.019) & .278 (.054) & .253 (.064) & .357 (.090) & .314 (.107) \\
No extrapolation & .125 (.012) & .126 (.012) & .125 (.012) & .126 (.012) & .125 (.012) & .126 (.012) \\
\bottomrule
\end{tabular}
\end{table}

\textbf{Ranges.} The 300 eigenvalues span six decades. Cut at 4, 16, 64 and 256 directions, the range from 65 to 256 covers 3.8 decades, and the twins put its energy in the wrong places. Cut by eigenvalue there are ten ranges, each with a factor of four. Both forms use eight draws and no self-check. The inputs of the panels spread less: on two of the three development panels of \cref{app:beyond} the ranges by count hold factors between 1.7 and 11, and on the third the last range holds a factor of 940 in directions with little energy. On these three panels the error with ranges by eigenvalue is .99 of that with ranges by count (geometric mean over panels and learners, both with 16 draws and the self-check). We recommend ranges by eigenvalue, because they are what \cref{prop:few} asks for.

\section{Same Energies, Same Difficulty: Two Checks}
\label{app:blind}
\textbf{Under the conditions of \cref{thm:blind}.} Sixty normal inputs in three groups of 20 with variances $1$, $1/4$ and $1/16$; yes-or-no outcomes; shocks shared by the 10 rows of a period. Function A leans on one input in each group, function B on all of them, and their energies are the same. \Cref{tab:blind} gives the $R^2$. For ridge regression and for a network trained with plain gradient steps and momentum the two functions are equally hard at every size, also where the network does worse than no forecast. The network of the exams, which is trained with Adam, finds B easier, and trees find A easier.

\begin{table}[ht]
\caption{Two functions with the same energies: mean $R^2$ over 120 draws for the first two learners, which are blind to rotations (standard errors up to .004), and over 24 draws for the other two (up to .005).}
\label{tab:blind}
\centering\small
\begin{tabular}{@{}lcccccccc@{}}
\toprule
& \multicolumn{2}{c}{Ridge} & \multicolumn{2}{c}{Network, plain steps} & \multicolumn{2}{c}{Network, Adam} & \multicolumn{2}{c}{Trees} \\
Rows & A & B & A & B & A & B & A & B \\
\midrule
300 & .257 & .259 & $-$.039 & $-$.038 & .034 & .051 & .260 & .156 \\
1,000 & .291 & .289 & $-$.096 & $-$.104 & .043 & .060 & .334 & .227 \\
3,000 & .299 & .299 & .175 & .178 & .046 & .066 & .372 & .237 \\
10,000 & .303 & .302 & .396 & .395 & .156 & .234 & .385 & .234 \\
\bottomrule
\end{tabular}
\end{table}

\textbf{On real inputs.} On eight development panels we fitted a linear function to all outcomes, called it the truth, and gave out outcomes from it with noise, 40\% of the variance signal. Then we turned its coefficients at random inside groups of principal directions, eight times, and trained the learners again. \Cref{tab:energies} gives the mean over nine sizes (six on the first three panels) of the absolute difference in $R^2$ between the function and its turned versions. With the ranges of the algorithm the difference is within the noise for ridge regression and a little above it for the network. For trees it is larger on the panels over time, whose inputs are single lagged values that trees can split on.

\begin{table}[ht]
\caption{Difference in $R^2$ between a function and the same function turned inside groups of directions, times 1,000, for ridge / trees / network. The last column is the noise: two halves of the learning sets for one function.}
\label{tab:energies}
\centering\small
\begin{tabular}{@{}lcccc@{}}
\toprule
Panel & Ranges 1--4, 5--16, \dots & Ranges 1, 2, 3--4, 5--8, \dots & One range & Noise \\
\midrule
Phone apps & 6 / 21 / 29 & 5 / 5 / 9 & 49 / 137 / 152 & 11 / 6 / 13 \\
Beauty products & 1 / 16 / 14 & 1 / 9 / 9 & 16 / 80 / 80 & 5 / 4 / 6 \\
Handwriting & 8 / 13 / 7 & 3 / 20 / 14 & 50 / 71 / 89 & 4 / 4 / 6 \\
Rivers, Switzerland & 5 / 32 / 6 & 1 / 26 / 3 & 2 / 27 / 6 & 11 / 11 / 12 \\
Air quality & 3 / 34 / 17 & 3 / 38 / 13 & 23 / 68 / 17 & 13 / 12 / 15 \\
Database load & 7 / 72 / 62 & 6 / 60 / 55 & 22 / 70 / 28 & 11 / 21 / 23 \\
Drug stores & 13 / 31 / 18 & 17 / 31 / 10 & 12 / 51 / 40 & 18 / 21 / 26 \\
Power meters & 30 / 86 / 37 & 22 / 59 / 30 & 32 / 95 / 58 & 22 / 32 / 37 \\
\midrule
Mean & 9 / 38 / 24 & 7 / 31 / 18 & 26 / 75 / 59 & 12 / 14 / 17 \\
\bottomrule
\end{tabular}
\end{table}

\section{The Panels of the Exams}
\label{app:panels}
\Cref{tab:sources,tab:panels} describe the first exam and \cref{tab:sourcesb,tab:panelsb} the second. We condition on the observed rows and availability pattern. Non-stock inputs and outcomes are standardised over the panel, with inputs clipped at five standard deviations. Stocks use daily cross-sectional normal scores from the available listings, excluding delisted names. Later lag features may contain observations used to construct earlier outcomes. All methods use the same preprocessing. The reference learner trains on available rows in the preceding window with the label gap respected. The pilot samples periods without replacement from the full span. Baselines use the same labelled pilots as the twins. The main twin model also uses the unlabelled target inputs.

\begin{table}[ht]
\caption{Sources of the first fourteen panels. For non-stock panels, each outcome compares the later transformed value to its recent mean. Stocks use daily normal scores. The two cities are Beijing and London, and the stock markets are Israel, Saudi Arabia and Brazil.}
\label{tab:sources}
\centering\footnotesize\setlength\tabcolsep{4pt}
\begin{tabular}{@{}llll@{}}
\toprule
Panel & Source & Period & Outcome \\
\midrule
Rivers, Brazil & \citet{chagas2020camels} & week & log flow, 2nd week ahead, against 4 weeks \\
Rivers, India & \citet{mangukiya2025camels} & week & same \\
Rivers, Switzerland & \citet{hoge2023camels} & week & same \\
Rain, Brazil, 1970--99 & \citet{menne2012overview} & week & root of rain, 2nd week ahead, against 52 \\
Rain, Germany, 1970--2019 & \citet{menne2012overview} & week & same \\
Wind, US, 1996--2022 & \citet{menne2012overview} & week & wind speed, 2nd week ahead, against 52 \\
Air quality, two cities & \citet{godahewa2021monash}, KDD Cup 2018 & 6 hours & log level 24 hours ahead, against 7 days \\
Database load & \citet{vanrenen2024why} & hour & log queries 24 hours ahead, against 7 days \\
Power meters, London & \citet{godahewa2021monash} & day & log use 7 days ahead, against 28 days \\
Drug stores & Rossmann store sales (Kaggle) & day & log sales 7 days ahead, against 28 days \\
Online grocer & Rohlik sales (Kaggle) & day & same \\
Stocks, three countries & Yahoo Finance, 2011--2026 & day & normal score of the 5-day return \\
\bottomrule
\end{tabular}
\end{table}

\begin{table}[ht]
\caption{First exam: mean absolute error of the predicted $R^2$, times 1,000, for ridge / trees / network. The second column gives the real $R^2$ of ridge regression at the smallest and at the largest size. Entries are rounded from the archived four-decimal scores.}
\label{tab:panels}
\centering\footnotesize\setlength\tabcolsep{4pt}
\begin{tabular}{@{}lcccccc@{}}
\toprule
Panel & Real $R^2$, ridge & Twins & Simulated $X$ & Entities $\times$ time & MMF4 & Noise of real $R^2$ \\
\midrule
Rivers, Brazil & .18 to .24 & 23 / 22 / 17 & 22 / 24 / 16 & 18 / 31 / 58 & 23 / 25 / 58 & 5 / 5 / 4 \\
Rivers, India & .33 to .39 & 19 / 26 / 15 & 28 / 37 / 45 & 21 / 32 / 67 & 26 / 37 / 65 & 11 / 11 / 11 \\
Rivers, Switzerland & .09 to .23 & 47 / 49 / 24 & 39 / 39 / 18 & 52 / 54 / 56 & 68 / 84 / 59 & 16 / 15 / 10 \\
Rain, Brazil & .17 to .24 & 21 / 23 / 20 & 20 / 22 / 24 & 13 / 27 / 26 & 18 / 25 / 27 & 14 / 16 / 12 \\
Rain, Germany & $-$.14 to .01 & 23 / 15 / 11 & 29 / 37 / 15 & 30 / 39 / 20 & 44 / 47 / 25 & 12 / 11 / 7 \\
Wind, US & .18 to .25 & 27 / 29 / 30 & 23 / 28 / 27 & 18 / 26 / 55 & 25 / 43 / 57 & 15 / 15 / 13 \\
Air quality & .01 to .14 & 34 / 44 / 38 & 31 / 43 / 33 & 44 / 57 / 42 & 68 / 93 / 47 & 21 / 21 / 19 \\
Database load & .41 to .49 & 27 / 34 / 48 & 28 / 35 / 65 & 36 / 42 / 142 & 32 / 37 / 142 & 8 / 10 / 8 \\
Power meters & .07 to .13 & 15 / 15 / 11 & 16 / 16 / 11 & 21 / 36 / 29 & 18 / 19 / 24 & 9 / 9 / 8 \\
Drug stores & .33 to .60 & 42 / 62 / 28 & 48 / 55 / 75 & 62 / 106 / 105 & 116 / 185 / 116 & 43 / 39 / 33 \\
Online grocer & .07 to .15 & 17 / 22 / 14 & 21 / 30 / 21 & 19 / 44 / 40 & 23 / 45 / 37 & 7 / 9 / 7 \\
Stocks, Israel & $-$.01 to .01 & 4 / 5 / 3 & 4 / 5 / 3 & 8 / 43 / 8 & 6 / 16 / 5 & 2 / 1 / 1 \\
Stocks, Saudi Arabia & $-$.08 to .00 & 5 / 6 / 3 & 4 / 6 / 3 & 8 / 33 / 6 & 6 / 10 / 4 & 2 / 2 / 1 \\
Stocks, Brazil & $-$.08 to .01 & 3 / 3 / 3 & 3 / 4 / 3 & 6 / 37 / 7 & 4 / 12 / 5 & 2 / 2 / 1 \\
\bottomrule
\end{tabular}
\end{table}

\begin{table}[ht]
\caption{Sources of the thirteen panels of the second exam.}
\label{tab:sourcesb}
\centering\footnotesize\setlength\tabcolsep{4pt}
\begin{tabular}{@{}llll@{}}
\toprule
Panel & Source & Period & Outcome \\
\midrule
Rivers, Australia & \citet{fowler2025camels} & week & log flow, 2nd week ahead, against 4 weeks \\
Rivers, Danube & \citet{klingler2021lamah} & week & same \\
Groundwater, Germany & \citet{ohmer2026gems} & week & level 4 weeks ahead, against 26 weeks \\
River oxygen, US & \citet{yan2026daily} & day & dissolved oxygen 7 days ahead, against 28 days \\
Rain, South Africa, 1955--94 & \citet{menne2012overview} & week & root of rain, 2nd week ahead, against 52 \\
Rain, Canada, 1960--2009 & \citet{menne2012overview} & week & same \\
Wind, Nordic, 1995--2022 & NOAA Global Summary of the Day & week & wind speed, 2nd week ahead, against 52 \\
Road traffic, Los Angeles & \citet{li2018diffusion} & hour & speed 24 hours ahead, against 7 days \\
Heat pumps, Switzerland & \citet{brudermueller2025heapo} & day & log use 7 days ahead, against 28 days \\
Pasta sales & \citet{mancuso2021machine} & day & log sales 7 days ahead, against 28 days \\
Stocks, three countries & Yahoo Finance & day & normal score of the 5-day return \\
\bottomrule
\end{tabular}
\end{table}

\begin{table}[ht]
\caption{Second exam: mean absolute error of the predicted $R^2$, times 1,000, for ridge / trees / network, as in \cref{tab:panels}.}
\label{tab:panelsb}
\centering\footnotesize\setlength\tabcolsep{4pt}
\begin{tabular}{@{}lccccc@{}}
\toprule
Panel & Real $R^2$, ridge & Twins & Entities $\times$ time & MMF4 & Noise of real $R^2$ \\
\midrule
Rivers, Australia & .16 to .23 & 31 / 33 / 27 & 34 / 34 / 48 & 34 / 42 / 49 & 8 / 9 / 8 \\
Rivers, Danube & .10 to .21 & 50 / 39 / 19 & 52 / 38 / 56 & 61 / 67 / 57 & 16 / 18 / 10 \\
Groundwater, Germany & .51 to .58 & 38 / 36 / 34 & 32 / 43 / 144 & 39 / 48 / 146 & 20 / 21 / 22 \\
River oxygen, US & .20 to .30 & 23 / 18 / 20 & 42 / 48 / 67 & 47 / 71 / 69 & 18 / 18 / 19 \\
Rain, South Africa & .11 to .18 & 9 / 14 / 10 & 12 / 30 / 24 & 20 / 33 / 28 & 16 / 16 / 15 \\
Rain, Canada & .06 to .09 & 12 / 15 / 12 & 13 / 36 / 27 & 15 / 24 / 25 & 5 / 5 / 5 \\
Wind, Nordic & .10 to .20 & 28 / 30 / 33 & 30 / 42 / 57 & 36 / 51 / 61 & 16 / 15 / 13 \\
Road traffic, Los Angeles & .42 to .56 & 46 / 56 / 44 & 52 / 71 / 197 & 55 / 63 / 200 & 18 / 20 / 18 \\
Heat pumps, Switzerland & .11 to .23 & 58 / 85 / 50 & 51 / 105 / 63 & 66 / 142 / 68 & 18 / 28 / 24 \\
Pasta sales & .04 to .10 & 12 / 12 / 8 & 23 / 18 / 16 & 24 / 41 / 17 & 8 / 10 / 8 \\
Stocks, Italy & $-$.05 to .01 & 5 / 3 / 3 & 8 / 36 / 6 & 6 / 8 / 3 & 1 / 2 / 1 \\
Stocks, Singapore & $-$.05 to .01 & 5 / 4 / 3 & 9 / 36 / 6 & 6 / 10 / 4 & 1 / 2 / 1 \\
Stocks, South Africa & $-$.12 to .00 & 6 / 4 / 1 & 6 / 31 / 6 & 5 / 9 / 2 & 2 / 2 / 1 \\
\bottomrule
\end{tabular}
\end{table}

\textbf{Kinds of source.} Panels of one source are not independent. If the eight kinds of source of the first exam and the six of the second (water, weather, traffic, energy, sales, stocks) are drawn instead of the panels, the intervals of the ratios, in the order of \cref{tab:exam}, are [.43, .72], [.51, .62], [.51, .64], [.46, .58], [.42, .59], [.50, .63] and [.53, .65] in the first exam and [.39, .66], [.51, .59], [.50, .62], [.47, .57], [.35, .57], [.48, .65] and [.51, .60] in the second. With one kind left out in turn the ratios lie between .48 and .64 and between .43 and .61.

\textbf{Each learner alone.} In the second exam every one of the 21 intervals (three learners, seven rivals) lies below 1. The highest upper end is .92, for ridge regression against the entities $\times$ time law.

\textbf{Bias.} The mean of predicted minus real $R^2$ is .012 and .015 for ridge regression in the two exams, .011 and .013 for trees, and .002 and .008 for the network. For the rivals it lies between .009 and .052 for ridge regression and trees, except $-.007$ and $-.001$ for the entities $\times$ time law on trees, and between $-.033$ and $-.017$ for the network.

\textbf{The exact form of the law in entities and time.} \citet{ooi2025longer} model correlation as $K_0/\sqrt{1+K_1/W+K_2/(NW)}$ after mapping participants to periods and scan duration to rows per period. We linearise the squared model in $1/W$ and $1/(NW)$ and fit this approximation to $R^2$. Fitting the squared model to the squared uncentred correlation at the same points gives .92 times the error of the linear approximation in the first exam and .96 in the second. Fitting it to $R^2$ gives ratios of 1.08 and 1.20. This is a supplementary comparison.

\textbf{Panel construction.} For the US wind panel, constant features in a pilot are omitted consistently in the block calculations. US river oxygen observations cover May--October. We index observed days consecutively so that training windows count days with data. Excluding this panel leaves all second-exam ratios at or below .59. The Danube panel uses the LamaH-CE RDF conversion by Herath and Degbelo (Zenodo 16739167), groundwater uses GEMS-GER v5 (Zenodo 24277110), and traffic uses Kwak's METR-LA CSV (Zenodo 5724362).

\section{Further Runs}
\label{app:runs}
\textbf{The transformer.} Its inputs are the last 64 values of the entity minus their mean over the reference window, and beside them the level, the spread, means over all entities and over the group, the calendar and facts known in advance. Following the patching idea of \citet{nie2023time}, we form eight patches of eight values and use one more token for the other inputs. The network has two layers, 32 numbers a token and four heads. It is trained with AdamW in batches of 256, for three passes over the rows but at least 100 and at most 800 steps. Step size (.003) and weight decay (10) were chosen among ten pairs by the real accuracy on the wind panel of the second exam, which is not scored. The six panels are those of the second exam with at least 64 periods of history, one for each source: rivers in Australia, groundwater, oxygen in rivers, rain in Canada, heat pumps and pasta sales. Outcomes and entities are those of the second exam. The learner and the inputs are new. Because the transformer is slow, a pilot gets eight draws instead of sixteen, the cross-validation is repeated twice instead of four times, and the real accuracy comes from up to 24 learning sets.

\begin{table}[ht]
\caption{The run on raw histories: error of the twins divided by the error of each rival for every learner, with 95\% interval over the six panels. Last lines: share of the real accuracies inside the ranges of \cref{eq:range}.}
\label{tab:seq}
\centering\small
\begin{tabular}{@{}lccccc@{}}
\toprule
 & Transformer & Network & Trees & Ridge & All four \\
\midrule
Entities $\times$ time law & .21 [.10, .49] & .42 [.36, .49] & .59 [.51, .66] & .81 [.60, 1.01] & .46 [.35, .61] \\
Power law in rows & .16 [.10, .26] & .43 [.36, .49] & .47 [.37, .56] & .43 [.30, .61] & .34 [.27, .43] \\
MMF4 & .38 [.31, .48] & .41 [.35, .49] & .45 [.35, .52] & .71 [.61, .83] & .47 [.41, .54] \\
Curve ensemble & .18 [.10, .30] & .45 [.38, .53] & .35 [.26, .45] & .43 [.29, .59] & .33 [.26, .42] \\
No extrapolation & .31 [.21, .45] & .39 [.33, .46] & .50 [.40, .59] & .63 [.48, .78] & .44 [.35, .53] \\
APEx-GP, power law & .15 [.09, .26] & .44 [.37, .52] & .35 [.25, .45] & .47 [.33, .66] & .32 [.25, .42] \\
APEx-GP, arctan & .31 [.20, .46] & .42 [.35, .48] & .54 [.42, .66] & .65 [.52, .80] & .46 [.37, .55] \\
\midrule
50 / 80 / 95\% range & .56 / .76 / .87 & .60 / .82 / .94 & .62 / .81 / .91 & .54 / .81 / .94 & .58 / .80 / .91 \\
The same, draws alone & .36 / .59 / .73 & .31 / .56 / .73 & .32 / .53 / .70 & .26 / .45 / .60 & .31 / .53 / .69 \\
\bottomrule
\end{tabular}
\end{table}

For sizes at which the transformer has positive reference $R^2$, the ratios are .11 to .34, and at the largest size alone .08 to .42. Its mean error is .035: .011 to .037 on five panels and .100 on the heat pumps, where 95\% intervals cover 63\% of reference scores across the four learners. On the other five panels pooled coverage is 94 to 99\%. Among the four learners the twins name the best one in 58\% of the cases and lose .0031 of $R^2$, the best baseline hit rate is 48\% and the lowest baseline regret .0099.

\textbf{Other sizes of the pilot.} The 14 panels, the three learners, the targets and the real accuracies are those of the first exam. A pilot gets \cref{alg:twins} with sixteen draws, and every panel four pilots of each size. The rivals are cross-validated at sizes that fit the pilot, at a quarter, a half and all of its rows a period. The rule was the one of the main evaluations, applied to each size by itself, and for the ranges it asked that over the four new sizes the 80\% range hold between 70 and 90\% of the real accuracies and the 95\% range at least 85\%. We include $300\times10$ as a reference. Averaged geometrically the error at 100 periods is .024 for the twins, and the best baseline has .021 at 600 periods.

\begin{table}[ht]
\caption{Other sizes of the pilot, periods $\times$ rows: error of the twins divided by the error of each rival, with 95\% interval over the 14 panels of the first exam. Below: mean error of the predicted $R^2$, and share of the real accuracies inside the ranges of \cref{eq:range}.}
\label{tab:sizes}
\centering\small
\begin{tabular}{@{}lccccc@{}}
\toprule
 & $100\times10$ & $600\times10$ & $300\times3$ & $300\times30$ & $300\times10$ \\
\midrule
Entities $\times$ time law & .47 [.36, .60] & .51 [.43, .61] & .51 [.41, .63] & .63 [.55, .72] & .51 [.41, .62] \\
Power law in rows & .41 [.33, .51] & .52 [.43, .62] & .49 [.38, .61] & .60 [.52, .69] & .52 [.45, .59] \\
MMF4 & .42 [.30, .57] & .52 [.43, .62] & .44 [.33, .58] & .61 [.49, .73] & .52 [.46, .58] \\
Curve ensemble & .37 [.30, .47] & .48 [.40, .57] & .43 [.32, .57] & .61 [.50, .71] & .49 [.42, .55] \\
No extrapolation & .53 [.42, .67] & .37 [.31, .45] & .55 [.45, .66] & .42 [.34, .51] & .46 [.38, .54] \\
APEx-GP, power law & .42 [.34, .51] & .48 [.41, .56] & .52 [.40, .65] & .64 [.54, .73] & .54 [.47, .61] \\
APEx-GP, arctan & .56 [.47, .66] & .55 [.45, .68] & .51 [.38, .65] & .64 [.53, .75] & .55 [.48, .61] \\
\midrule
Closest rival, ridge alone & .84 [.69, 1.00] & .81 [.64, 1.01] & .80 [.63, .98] & .98 [.87, 1.10] & .77 [.62, .95] \\
Closest rival, trees alone & .48 [.34, .65] & .59 [.45, .74] & .57 [.41, .77] & .70 [.56, .84] & .50 [.41, .61] \\
Closest rival, network alone & .60 [.48, .74] & .41 [.29, .57] & .49 [.38, .63] & .61 [.46, .77] & .47 [.37, .59] \\
\midrule
Mean error, twins & .029 & .017 & .028 & .019 & .021 \\
Mean error, best rival & .055 & .033 & .053 & .032 & .039 \\
50 / 80 / 95\% range & .56 / .81 / .91 & .50 / .77 / .88 & .55 / .78 / .90 & .47 / .74 / .88 & .52 / .76 / .86 \\
The same, draws alone & .22 / .44 / .64 & .27 / .46 / .64 & .27 / .46 / .61 & .23 / .43 / .59 & .27 / .46 / .63 \\
\bottomrule
\end{tabular}
\end{table}

\textbf{Learners that tune themselves.} Ridge regression chooses its penalty from nine values between $10^{-2}$ and $10^2$. Boosted trees choose 25, 50, 100, 200 or 400 trees with 4, 8 or 31 leaves. Both choose on the last fifth of the rows they are trained on and are then trained on all of them, at every size, on twins as on real outcomes. The panels are those of the first exam with pilots of $300\times10$, four pilots, eight draws and real accuracies from up to 24 learning sets. The rule was that of the exams for both learners together, and it is met (\cref{tab:tuned}).

\begin{table}[ht]
\caption{Left: learners that tune themselves, error of the twins divided by the error of each rival, with 95\% interval over 14 panels. Right: ranges of the twins and of APEx-GP at the four other sizes of the pilot, share of the real accuracies inside the 50, 80 and 95\% range, and continuous ranked probability score (CRPS) with a normal law.}
\label{tab:tuned}
\centering\small
\begin{tabular}[t]{@{}lccc@{}}
\toprule
 & Both & Ridge & Trees \\
\midrule
Entities $\times$ time law & .60 [.49, .75] & .74 [.59, .90] & .50 [.38, .65] \\
Power law in rows & .65 [.54, .80] & .66 [.53, .84] & .65 [.52, .82] \\
MMF4 & .62 [.53, .74] & .70 [.60, .83] & .56 [.45, .69] \\
Curve ensemble & .53 [.43, .67] & .54 [.43, .70] & .52 [.41, .67] \\
No extrapolation & .60 [.50, .70] & .69 [.59, .81] & .52 [.42, .62] \\
APEx-GP, power law & .61 [.51, .75] & .63 [.50, .80] & .59 [.48, .73] \\
APEx-GP, arctan & .66 [.56, .79] & .77 [.64, .93] & .57 [.47, .70] \\
\bottomrule
\end{tabular}\hfill
\begin{tabular}[t]{@{}lcc@{}}
\toprule
 & Inside & CRPS \\
\midrule
Twins & .52 / .77 / .89 & .018 \\
Twins, draws alone & .25 / .45 / .62 & .018 \\
APEx-GP, power law & .16 / .27 / .37 & .044 \\
APEx-GP, arctan & .19 / .32 / .43 & .046 \\
\bottomrule
\end{tabular}
\end{table}

\textbf{The range of the rival.} APEx-GP is a Gaussian process and states a posterior standard deviation. We take it at the target size with the noise of the curve included. Averaged geometrically over panels and learners the CRPS of the twins is .45 [.39, .51] and .50 [.43, .56] of that of its two forms at the four other sizes, and .49 [.44, .55] and .49 [.44, .53] over the 27 panels of both exams, on 13 of which \cref{eq:range} was found.

\section{Separate Evaluations of the Ridge Formula}
\label{app:earlier}
The ridge formula of \cref{app:formula} was assessed on three sets of panels separate from the twin evaluations. \Cref{tab:earlier} gives its error ratios. Against the independent-row approximation, the first interval includes one. In the third set, resampling the four sources instead of individual panels gives .91 [.83, 1.02].

\begin{table}[ht]
\caption{Error of the ridge formula divided by the error of each baseline.}
\label{tab:earlier}
\centering\small
\begin{tabular}{@{}lccc@{}}
\toprule
Rival & First (17 panels) & Second (17 panels) & Third (14 panels) \\
\midrule
Power law in rows & .24 [.17, .35] & .27 [.20, .38] & .77 [.68, .85] \\
Entities $\times$ time law & .33 [.24, .46] & .33 [.23, .46] & .67 [.54, .80] \\
No extrapolation & .27 [.20, .36] & .26 [.18, .38] & .73 [.65, .81] \\
Same formula, all rows independent & .76 [.55, 1.03] & .54 [.43, .69] & .91 [.86, .97] \\
\bottomrule
\end{tabular}
\end{table}

\section{Beyond Panels over Time}
\label{app:beyond}
The paper is about panels over time. This section asks what is left of the method elsewhere: for rows of text or images that come in groups, for tables with independent rows, and for a learner that brings knowledge of its own. The first part consists of two more one-time exams with frozen rules, the rest is exploration.

\subsection{Text and images in groups}
\label{app:panels2}
Here a group takes the place of a period: the reviews of one hotel, the stories with one byline, the pictures of one patient. A pilot has 100 groups with 10 rows, and the largest target for each panel ranges from 3.64 to 19.96 times its size. Learners see 384 numbers from a fixed public encoder. Learners, error and rule are those of \cref{sec:exam}, with both forms of APEx-GP as registered rivals.

\textbf{Results.} Both exams were passed (\cref{tab:beyond}): the error of the twins is .29 to .63 of that of the seven rivals on the twelve panels of the first and .38 to .69 on the eight panels of the second. On these panels the twins name the best of the three learners in 83\% of the cases.

\textbf{Groups and periods.} A group label may predict persistent features of its members. Row-wise twins gave lower error on nine of twelve and six of eight panels, with error ratios .24--.53 and .34--.62 against the seven baselines. The first comparison uses two row-wise draws against sixteen adjusted draws. The second uses sixteen draws per method without adjustment.

\textbf{Group effects and inputs.} Dependence between group effects and inputs is a classical concern in panel models \citep{mundlak1978pooling}. We compare the structured and pooled covariance fits of \cref{app:details} on the same eight panels. The pooled fit has .51 [.31, .83] of the error of the structured fit.

\begin{table}[ht]
\caption{Two exams on text and images: error of the twins divided by that of each rival, with 95\% interval over panels.}
\label{tab:beyond}
\centering\small
\begin{tabular}{@{}lccccc@{}}
\toprule
Rival & All learners & Panels won & Ridge & Trees & Network \\
\midrule
\multicolumn{6}{@{}l}{\emph{Twelve panels, structured fit}} \\
Entities $\times$ time law & .29 [.23, .37] & 12 of 12 & .17 [.13, .22] & .42 [.34, .54] & .34 [.27, .44] \\
Power law in rows & .43 [.35, .54] & 11 of 12 & .23 [.16, .34] & .64 [.48, .89] & .55 [.45, .68] \\
MMF4 & .61 [.51, .75] & 11 of 12 & .54 [.43, .69] & .73 [.58, .95] & .57 [.46, .72] \\
Curve ensemble & .39 [.32, .49] & 11 of 12 & .17 [.13, .23] & .57 [.46, .75] & .61 [.48, .82] \\
No extrapolation & .46 [.38, .57] & 11 of 12 & .33 [.26, .43] & .63 [.52, .79] & .47 [.38, .59] \\
APEx-GP, power law & .63 [.51, .79] & 11 of 12 & .52 [.37, .74] & .65 [.50, .89] & .73 [.59, .91] \\
APEx-GP, arctan & .55 [.43, .71] & 10 of 12 & .26 [.17, .42] & 1.02 [.81, 1.28] & .62 [.50, .80] \\
\midrule
\multicolumn{6}{@{}l}{\emph{Eight more panels, pooled fit}} \\
Entities $\times$ time law & .38 [.31, .46] & 8 of 8 & .28 [.20, .36] & .48 [.40, .58] & .42 [.35, .50] \\
Power law in rows & .52 [.42, .61] & 8 of 8 & .37 [.25, .52] & .59 [.43, .80] & .63 [.55, .75] \\
MMF4 & .69 [.60, .79] & 8 of 8 & .67 [.52, .81] & .79 [.68, .93] & .63 [.50, .79] \\
Curve ensemble & .48 [.35, .64] & 8 of 8 & .32 [.18, .50] & .52 [.38, .73] & .67 [.53, .87] \\
No extrapolation & .54 [.46, .64] & 8 of 8 & .48 [.37, .60] & .65 [.55, .79] & .50 [.42, .62] \\
APEx-GP, power law & .62 [.51, .75] & 8 of 8 & .63 [.48, .82] & .56 [.40, .79] & .69 [.56, .85] \\
APEx-GP, arctan & .67 [.53, .82] & 8 of 8 & .43 [.26, .65] & .96 [.83, 1.18] & .71 [.56, .95] \\
\bottomrule
\end{tabular}
\end{table}

\textbf{Panels.} The development panels cover Amazon beauty reviews \citep{hou2024bridging}, mobile app reviews and FEMNIST handwriting \citep{caldas2018leaf}. One rule built every panel: groups with at least $n$ rows, where $n$ is the first of 20, 40, 80, 160 that gives 40,000 rows in all (if none does, the one that gives most, with at least 300 groups). Groups and rows are drawn at random. Text becomes 384 numbers by all-MiniLM-L6-v2 \citep{wang2020minilm} with mean pooling and unit normalisation. Images become 384 numbers by the small DINOv2 model \citep{oquab2023dinov2} at $126\times126$ pixels. The encoders are fixed. Groups are treated as periods, with test groups that are never training groups, and there is no order in time.

\begin{table}[ht]
\caption{The twelve panels of the first exam on text and images, groups $\times$ rows a group.}
\label{tab:sources2}
\centering\scriptsize\setlength\tabcolsep{3pt}
\begin{tabular}{@{}llllll@{}}
\toprule
Panel & Group & Outcome & Size & File & Source \\
\midrule
Hotels & hotel & score of the review & $1000\times40$ & Dricz/515k-Hotel-Reviews-In-Europe & Booking.com, Kaggle \\
Drugs & drug & rating by the patient & $404\times80$ & lewtun/drug-reviews & \citet{grasser2018aspect} \\
Comments & news article & toxicity & $2000\times20$ & pangwei/wilds-civilcomments & \citet{borkan2019nuanced,koh2020wilds} \\
Employers & firm & rating by the employee & $350\times80$ & sohaibmalik/glassdoor\_reviews & Glassdoor \\
Recipes & recipe & rating & $1844\times20$ & everyinfra/food-com-recipes-user-reviews & Food.com \\
Beers & beer & overall score & $2000\times20$ & tlam25/beeradvocate\_full1m5 & \citet{mcauley2012learning} \\
Books & book & stars & $2000\times20$ & vngclinh/goodreads-reviews & \citet{wan2018item} \\
Films & film & critic: fresh or rotten & $2000\times20$ & haoxianc/andrezaza\_clapper-massive-\dots & Rotten Tomatoes, Kaggle \\
Wines & winery & log price & $1984\times20$ & spawn99/wine-reviews & Wine Enthusiast, Kaggle \\
Paintings & painter & portrait or not & $328\times80$ & Artificio/WikiArt\_Full & WikiArt \\
NIH ChestX-ray14 & patient & any finding & $877\times20$ & arudaev/chest-xray-14-320 & \citet{wang2017chestx} \\
Faces & person & smiling or not & $1245\times20$ & flwrlabs/celeba & \citet{liu2015deep} \\
\bottomrule
\end{tabular}
\end{table}

\begin{table}[ht]
\caption{Errors on the first twelve panels, in thousandths of $R^2$, for ridge regression / trees / network. ``Real'': range of the real $R^2$ over learners and sizes. The noise of the real accuracies is the last column.}
\label{tab:errors2}
\centering\scriptsize\setlength\tabcolsep{3.5pt}
\begin{tabular}{@{}lccccccc@{}}
\toprule
Panel & Real & Twins & Without self-check & APEx-GP, arctan & MMF4 & Entities $\times$ time & Noise \\
\midrule
Hotels & .13 to .38 & 34 / 27 / 33 & 39 / 35 / 38 & 205 / 19 / 38 & 69 / 42 / 43 & 215 / 73 / 85 & 7 / 5 / 8 \\
Drugs & $-$.22 to .27 & 24 / 23 / 19 & 24 / 24 / 17 & 148 / 21 / 42 & 63 / 38 / 47 & 261 / 74 / 90 & 8 / 6 / 11 \\
Comments & $-$.04 to .30 & 40 / 30 / 32 & 47 / 34 / 33 & 204 / 38 / 53 & 91 / 33 / 58 & 283 / 87 / 100 & 7 / 4 / 7 \\
Employers & .17 to .49 & 28 / 23 / 26 & 28 / 25 / 25 & 133 / 24 / 49 & 43 / 38 / 53 & 144 / 49 / 60 & 9 / 6 / 12 \\
Recipes & $-$.15 to .21 & 28 / 17 / 22 & 25 / 18 / 20 & 195 / 40 / 50 & 105 / 31 / 58 & 292 / 82 / 97 & 8 / 4 / 7 \\
Beers & $-$.09 to .23 & 38 / 25 / 30 & 43 / 31 / 33 & 183 / 17 / 49 & 68 / 34 / 44 & 248 / 55 / 83 & 10 / 5 / 7 \\
Books & $-$.04 to .29 & 29 / 20 / 16 & 31 / 20 / 17 & 219 / 25 / 42 & 82 / 28 / 57 & 254 / 67 / 95 & 7 / 4 / 6 \\
Films & $-$.09 to .26 & 28 / 23 / 28 & 41 / 47 / 37 & 249 / 24 / 68 & 51 / 21 / 54 & 227 / 46 / 81 & 6 / 4 / 6 \\
Wines & .01 to .31 & 106 / 86 / 96 & 112 / 90 / 98 & 154 / 39 / 46 & 102 / 37 / 69 & 278 / 81 / 118 & 9 / 6 / 9 \\
Paintings & .25 to .58 & 54 / 43 / 48 & 56 / 48 / 51 & 85 / 40 / 59 & 60 / 55 / 57 & 122 / 54 / 63 & 22 / 19 / 26 \\
Chest x-rays & $-$.38 to .09 & 29 / 24 / 19 & 28 / 24 / 19 & 115 / 33 / 31 & 69 / 42 / 25 & 233 / 49 / 64 & 11 / 8 / 9 \\
Faces & .36 to .58 & 33 / 21 / 23 & 32 / 21 / 24 & 18 / 16 / 44 & 30 / 61 / 53 & 125 / 69 / 91 & 8 / 8 / 11 \\
\bottomrule
\end{tabular}
\end{table}

\begin{table}[ht]
\caption{The eight panels of the second exam on text and images, built by the same rule.}
\label{tab:sources3}
\centering\scriptsize\setlength\tabcolsep{3pt}
\begin{tabular}{@{}llllll@{}}
\toprule
Panel & Group & Outcome & Size & File & Source \\
\midrule
Professors & professor & stars of the review & $2000\times20$ & ricebucket/RateMyProfessor\_1.4M\_row & RateMyProfessors \\
Jobs & company & entry level or not & $756\times20$ & datastax/linkedin\_job\_listings & LinkedIn, Kaggle \\
News & byline & politics or not & $447\times40$ & heegyu/news-category-dataset & \citet{misra2022news} \\
Messages & user & positive or negative & $2000\times20$ & bdanko/sentiment140 & \citet{go2009twitter} \\
Games & game & recommended or not & $343\times40$ & SebastianHops/steam-reviews-english, 3 of 165 files & Steam \\
Homes & host & log price & $368\times20$ & BrianLeung/AirBnbListings, 7 cities & Inside Airbnb \\
Songs & artist & $\log(1+\mathrm{views})$ & $620\times40$ & sebastiandizon/genius-song-lyrics, first 450 MB & Genius, Kaggle \\
Skin lesions & patient & log diameter & $500\times80$ & mrbrobot/isic-2024, 1 of 3 files & \citet{kurtansky2024slice} \\
\bottomrule
\end{tabular}
\end{table}

\begin{table}[ht]
\caption{Errors in thousandths of $R^2$ for ridge / trees / network on the eight panels. Twins use the pooled fit. Structured uses the full error covariance on the same pilots. The second column reports reference ridge accuracy at the two extreme sizes.}
\label{tab:errors3}
\centering\small\setlength\tabcolsep{4pt}
\begin{tabular}{@{}lcccccccc@{}}
\toprule
Panel & $R^2$ & Twins & Structured & APEx, arctan & APEx, power & MMF4 & Ent. $\times$ time & Noise \\
\midrule
Professors & .40 to .58 & 43 / 31 / 42 & 51 / 55 / 72 & 64 / 17 / 55 & 41 / 86 / 46 & 123 / 61 / 46 & 143 / 58 / 87 & 5 / 4 / 7 \\
Jobs & $-$.15 to .27 & 58 / 25 / 30 & 59 / 27 / 32 & 136 / 29 / 30 & 92 / 29 / 33 & 81 / 33 / 30 & 178 / 52 / 65 & 22 / 13 / 15 \\
News & .30 to .55 & 61 / 44 / 44 & 404 / 338 / 330 & 132 / 49 / 88 & 59 / 102 / 84 & 86 / 58 / 92 & 148 / 66 / 110 & 22 / 18 / 25 \\
Messages & .00 to .33 & 27 / 17 / 23 & 30 / 20 / 25 & 249 / 22 / 37 & 81 / 61 / 37 & 55 / 26 / 61 & 219 / 51 / 80 & 6 / 4 / 7 \\
Games & $-$.01 to .32 & 34 / 21 / 22 & 35 / 23 / 22 & 149 / 26 / 39 & 70 / 38 / 39 & 52 / 22 / 38 & 193 / 67 / 64 & 10 / 9 / 13 \\
Homes & .11 to .47 & 71 / 43 / 50 & 351 / 235 / 220 & 68 / 48 / 81 & 74 / 50 / 83 & 70 / 60 / 82 & 136 / 68 / 93 & 35 / 25 / 34 \\
Songs & .04 to .33 & 90 / 77 / 99 & 280 / 245 / 275 & 179 / 66 / 58 & 173 / 59 / 84 & 102 / 69 / 114 & 291 / 122 / 156 & 24 / 20 / 27 \\
Skin lesions & .16 to .42 & 34 / 30 / 27 & 34 / 30 / 27 & 46 / 38 / 60 & 70 / 76 / 60 & 44 / 29 / 53 & 131 / 71 / 84 & 10 / 8 / 9 \\
\bottomrule
\end{tabular}
\end{table}

\textbf{Group structure and signal orientation.} \Cref{tab:shuffled} reports two controls using a ridge fit on each panel as the signal. We first shuffle residual group means across groups and remaining residuals across rows. On news, homes and songs the share of between-group variance is higher for signal than for inputs (.64 versus .14, .69 versus .37, .61 versus .14). In a second control we also rotate the signal coefficients within each block of principal directions, preserving group energies. These controls separate dependence on the group from the orientation of the signal within blocks.

\begin{table}[ht]
\caption{Two controls: error of the predicted $R^2$ for ridge regression, without the self-check, and in brackets the mean of predicted minus real. ``None'': twins without shocks, every row a group of its own. All with 16 draws for each of eight pilots.}
\label{tab:shuffled}
\centering\footnotesize\setlength\tabcolsep{2.2pt}
\begin{tabular}{@{}lccccccccc@{}}
\toprule
 & \multicolumn{3}{c}{Real outcomes} & \multicolumn{3}{c}{Shocks shuffled} & \multicolumn{3}{c}{Shocks shuffled, signal turned} \\
\cmidrule(r){2-4}\cmidrule(r){5-7}\cmidrule{8-10}
Panel & Structured & Pooled & None & Structured & Pooled & None & Structured & Pooled & None \\
\midrule
Wines & .112 ($-$.112) & .039 ($-$.038) & .036 (+.032) & .059 ($-$.056) & .052 ($-$.044) & .035 (+.004) &  &  &  \\
Beers & .043 ($-$.042) & .024 ($-$.010) & .047 (+.033) & .033 ($-$.027) & .031 ($-$.016) & .030 (+.009) &  &  &  \\
Hotels & .039 ($-$.037) & .023 ($-$.019) & .024 ($-$.009) & .033 ($-$.022) & .032 ($-$.021) & .028 ($-$.014) &  &  &  \\
Films & .041 ($-$.041) & .035 (+.011) & .057 (+.053) & .035 ($-$.006) & .035 ($-$.004) & .028 (+.015) &  &  &  \\
News & .427 ($-$.427) & .088 (+.076) & .117 (+.117) & .111 ($-$.111) & .047 ($-$.017) & .041 (+.030) & .044 ($-$.015) & .044 ($-$.030) & .066 (+.026) \\
Homes & .381 ($-$.381) & .082 ($-$.062) & .091 (+.089) & .182 ($-$.182) & .108 ($-$.108) & .046 (+.030) & .036 (+.007) & .040 (+.001) & .077 (+.076) \\
Songs & .288 ($-$.288) & .099 ($-$.099) & .055 (+.053) & .125 ($-$.125) & .068 ($-$.066) & .079 (+.069) & .040 ($-$.024) & .044 ($-$.025) & .053 (+.052) \\
\bottomrule
\end{tabular}
\end{table}

\subsection{Tables with independent rows}
\label{app:iid}
We tried twelve tables from the benchmark of \citet{grinsztajn2022why}, with a pilot of 1,000 rows and targets of 2,000 to 230,000 rows (\cref{tab:iid}). We standardise each table and clip the outcomes before splitting the rows. This exploratory comparison uses the spectral cutoff in \cref{app:details}. For ridge regression the curve is the better tool here: its $R^2$ moves by at most .013 beyond 2,000 rows, so there is little to foresee.  On particulate matter the real $R^2$ of the network is .10 at 4,000 rows and .50 at 16,000. The pilot shows .09. The twins say .11 and .51.

\begin{table}[!htbp]
\caption{Twelve tables with independent rows. Error of the twins divided by the error of each baseline.}
\label{tab:iid}
\centering\small
\begin{tabular}{@{}lccc@{}}
\toprule
Rival & Ridge & Trees & Network \\
\midrule
Power law in rows & 1.18 & 1.01 & .34 \\
MMF4 & 1.63 & .74 & .34 \\
Curve ensemble & .97 & .85 & .32 \\
No extrapolation & 1.36 & .77 & .34 \\
\bottomrule
\end{tabular}
\end{table}

\subsection{A learner with knowledge of its own}
\label{app:bert}
We examine transfer to a pretrained transformer on Amazon beauty reviews (five-star ratings, 100 products with ten reviews each in the pilot). It has two layers and 128 units per token, pretrained on public text \citep{turc2019well}. It reads up to 32 tokens per review. We freeze the word embeddings and fine-tune about 0.4 million parameters with a learning rate that falls from $3\cdot10^{-4}$. The twins' functions live on the 384 numbers of another encoder.

With 5 and 20 reviews from each of up to 2,000 products, its reference $R^2$ ranges from .44 to .67. The twins predict .27 to .43, with mean absolute error .165 after adjustment versus .032 for the best baseline. At 500 rows the learner attains .44, compared with .26 for ridge on its initial features and .28 for ridge on its initial tangent features. This case illustrates the challenge of matching difficulty when the learner can adapt a pretrained representation unavailable to the twins.

\end{document}